\documentclass{article}
\pdfoutput=1
\usepackage[utf8]{inputenc}
\usepackage[T1]{fontenc}
\usepackage{iclr2027_conference,times}
\usepackage{microtype}
\usepackage{graphicx}
\usepackage{capt-of}
\usepackage{amsmath,amssymb}
\usepackage{booktabs}
\usepackage{multirow}
\usepackage{array}
\usepackage{algorithm}
\usepackage{algpseudocode}
\usepackage{placeins}
\usepackage{wrapfig}
\usepackage{needspace}
\usepackage{flafter}
\usepackage{xcolor}
\usepackage{colortbl}
\usepackage{pifont}
\newcommand{\cmark}{\ding{51}}
\newcommand{\xmark}{\ding{55}}
\usepackage[scaled=0.90]{inconsolata}
\usepackage[normalem]{ulem}
\usepackage{etoolbox}
\DeclareRobustCommand{\kwemph}[1]{{\itshape\uline{#1}}}
\definecolor{themecolor}{HTML}{16325C}
\definecolor{linkamber}{HTML}{8F5700}
\usepackage[colorlinks=true,linkcolor={red!60!black},citecolor=themecolor,urlcolor=linkamber,breaklinks=true]{hyperref}
\usepackage{url}
\AtBeginEnvironment{thebibliography}{\hypersetup{urlcolor=black}}
\newcommand{\R}{\mathbb{R}}

\definecolor{TableRank1}{HTML}{B1D3C5}
\definecolor{TableRank2}{HTML}{D1E5DC}
\definecolor{TableRank3}{HTML}{EDF3EF}
\newcommand{\rankcell}[2]{\cellcolor{TableRank#1}#2}
\newcommand{\methodname}{Flash4DGS}

\newcolumntype{L}[1]{>{\raggedright\arraybackslash}p{#1}}
\newcolumntype{C}[1]{>{\centering\arraybackslash}m{#1}}

\title{Flash4DGS: Fast and Compact 4D Gaussian\\
Splatting for Dynamic Scene Rendering}
\author{Guoxi Huang$^{1,2}$, Ge Gao$^{1}$, Zipeng Qi$^{3}$, Haoran Wang$^{1}$,\\
\textbf{Zeke Xie$^{4}$, Nantheera Anantrasirichai$^{1}$} \\[3pt]
\normalfont $^{1}$University of Bristol \quad $^{2}$Aston University \quad $^{3}$XYZ Embodied AI \\
\normalfont $^{4}$The Hong Kong University of Science and Technology (Guangzhou)
}

\iclrfinalcopy

\begin{document}
\brokenpenalty=10000
\clubpenalty=10000
\widowpenalty=10000
\emergencystretch=1.2em
\maketitle
\lhead{Accepted as a conference paper at ICLR 2027}
\setlength{\parskip}{3.2pt plus 0.8pt minus 0.8pt}
\begin{figure}[!h]
\centering
\includegraphics[width=\linewidth]{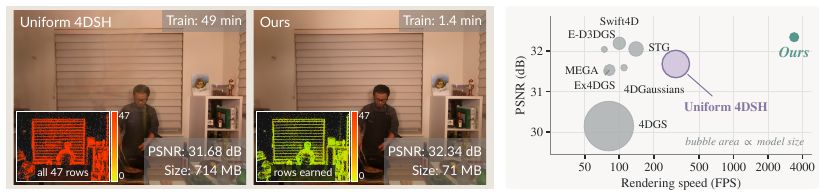}
\caption{\textbf{More appearance capacity is not always better.}
Uniform 4DSH assigns the full angular--temporal basis to every Gaussian regardless of need (left).
\methodname{} activates bands only after their joint update passes rendering verification, concentrating capacity where it improves reconstruction (middle).
On N3DV, this yields higher quality with far smaller models, shorter training, and much faster rendering (right).}
\label{fig:teaser}
\end{figure}

\begin{abstract}
\emergencystretch=2em
Capturing view- and time-dependent appearance with explicit Gaussian models
can be costly when every primitive receives a full angular--temporal basis.
Gaussians contribute unequally to rendered images, and their needs for
directional and temporal variation differ. Uniform allocation therefore
devotes storage and computation to capacity that may do little for
reconstruction. Useful extensions are hard to identify
before fitting them, because motion and residual magnitude are indirect cues, and
updates to different Gaussians can interact. We introduce \methodname{},
which activates appearance capacity only after verifying that
\kwemph{a concrete joint update improves rendering}. Starting from base color, we probe
candidate four-dimensional spherical-harmonic (4DSH) bands with zero
coefficients, preserving the current rendering. Cross-observation gradient
agreement yields bounded coefficient updates, accepted only if they jointly
lower the rendering loss on two disjoint sets of sampled observations
not used to construct them. We evaluate on Neural 3D Video, MeetRoom, Technicolor light-field, and VRU
Basketball. On Neural 3D Video, after the same 7k iterations on
the same backbone, our method improves PSNR over Uniform 4DSH by $0.86$\,dB
with $6.4\%$ of non-DC coefficient rows active and $4.8\times$ smaller models,
while rendering at $3387$ FPS. Code and pretrained weights are available at \url{https://github.com/BinCVER/Flash4DGS}.
\end{abstract}

\section{Introduction}
\label{sec:intro}

\begin{figure}[!t]
\centering
\includegraphics[width=\linewidth]{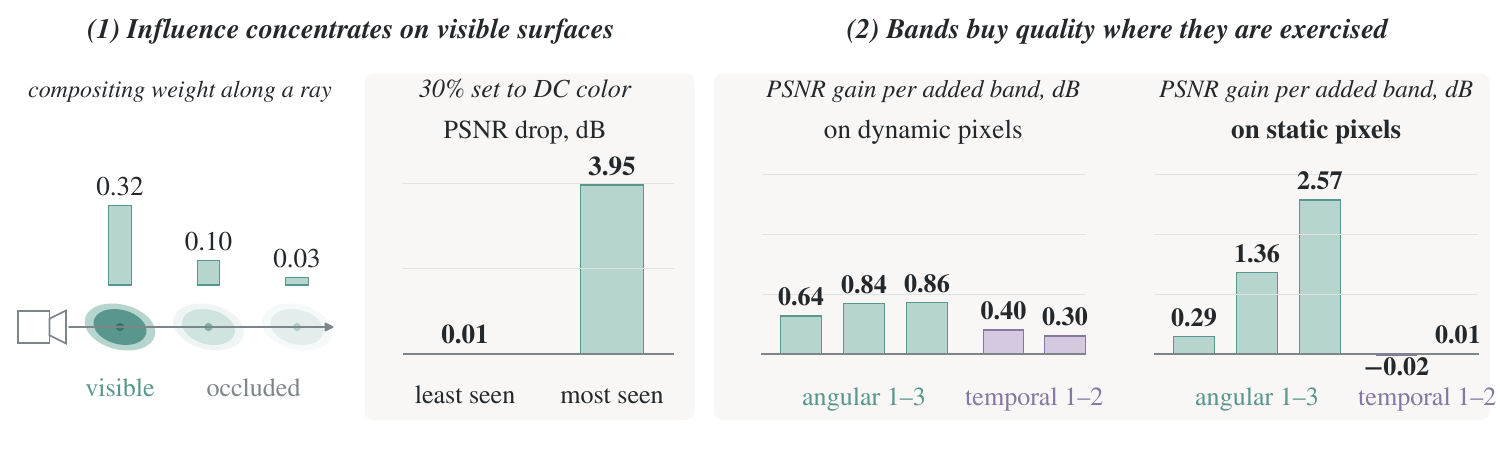}
\caption{\textbf{Appearance needs vary across Gaussians and variation modes.}
(1)~In a Uniform 4DSH model, reducing the least-seen $30\%$ of Gaussians to
base color barely affects reconstruction quality, whereas the same
restriction on the most-seen $30\%$ causes a large drop.
(2)~Angular bands improve both temporally stable and changing regions,
while temporal bands mainly improve changing ones.}
\label{fig:motivation}
\end{figure}

Reconstructing dynamic scenes from 2D images lets viewers revisit an event
from viewpoints that were never recorded.  For immersive AR/VR, these novel
views must be photorealistic and respond in real time as both the viewer
and the scene move.  Dynamic Gaussian Splatting brings this goal within
reach through explicit scene primitives and efficient rasterization
\citep{kerbl2023gaussians,wu2024fourdgaussians,yang2024rt4dgs}.
Beyond geometry, however, its efficiency also depends on how much
appearance complexity each Gaussian carries.

Appearance can be predicted by a shared neural decoder
\citep{li2024spacetime,zhang2025mega} or represented explicitly on each
Gaussian.  Spherical harmonics (SH) take the latter approach, expressing
color as a constant base plus directional terms
\citep{kerbl2023gaussians}.  4D spherical harmonics (4DSH) extend SH with terms that describe
color changes over time
\mbox{\citep{yang2024rt4dgs}}.  The temporal terms increase the number of
appearance coefficients by a factor of $3$.  Uniform 4DSH assigns this
full model to every Gaussian, giving a rarely visible primitive the same
capacity as one responsible for a changing surface highlight.

Across datasets, two observations challenge this uniform
allocation (Fig.~\ref{fig:motivation}): (1)~Gaussians behind visible
surfaces often have little influence on the rendered image.  \emph{Reducing
the least-seen $30\%$ of Gaussians to base color leaves reconstruction
quality nearly unchanged}, suggesting that much of their appearance
capacity is unnecessary. (2)~\emph{Directional color variation is needed
more widely than temporal color variation.}  In our
scenes, directional terms help in both static and dynamic image regions,
whereas temporal terms help mainly in dynamic ones.
Appearance requirements therefore vary across both Gaussians and types of
variation, yet Uniform 4DSH allocates every term to every Gaussian.

A naive strategy is to give less appearance capacity to Gaussians behind
visible surfaces and more to those on the surfaces.
However, a Gaussian hidden from one viewpoint
may be exposed from another, so its contribution must be assessed across
observations. Motion is also an incomplete guide to temporal appearance.
A moving surface need not change color over time,
whereas the lighting on a stationary surface may change.
These cues therefore motivate selective capacity without specifying how
to allocate it. Allocation should instead depend on whether additional
appearance capacity improves reconstruction across views and time.

The key challenge is to find promising updates to candidate bands and verify
their joint rendering gain before optimization. Prior work raises SH order
using weighted rendering residuals~\citep{liu2024efficientgs}, but residual
magnitude alone does not predict the effect of proposed coefficient updates.
Gaussians also contribute
jointly through alpha compositing, so individually promising coefficient
updates may interfere. We therefore use \kwemph{verified joint rendering gain}
as the criterion for activating new appearance capacity.

From a DC-only initialization, \methodname{} probes each Gaussian's next
candidate band with its coefficients set to $0$. These zero-point probes leave the
current rendering unchanged while measuring the candidate band's
first-order response to the residual, including the Gaussian's
compositing contribution. Cross-observation gradient agreement then
selects candidates and scales their bounded coefficient updates by how
consistent the update directions are across views and time.

Without further fitting, we render the proposed updates jointly and test
them on two disjoint sets of training observations not used to construct
the proposal. These finite-update checks account for interactions
among candidates that individual probes cannot capture. Only proposals
that reduce the loss on both sets activate their bands and enter subsequent
optimization. Capacity thus grows according to verified joint rendering gain,
without predefined surface labels, motion labels, or a fixed coefficient budget.

\Needspace{9\baselineskip}
\begingroup
\setlength{\leftmargini}{1.5em}
\setlength{\topsep}{3pt plus 1pt minus 1pt}
\setlength{\itemsep}{1pt}
\setlength{\parsep}{0pt}
Our contributions are:
\begin{itemize}
\item We show that dynamic Gaussian appearance redundancy stems from unequal primitive visibility and angular--temporal variation demand rather than motion alone.
\item We propose verification-gated appearance growth, activating candidate 4DSH bands only when bounded agreement updates improve joint rendering on disjoint observations.
\item We pair compact prefix storage (CPS) and cancellation-free factorized 4D slicing with a fused multi-view renderer across four benchmarks, reaching $3387$ FPS on N3DV after $1.4$\,min of training, with $6.4\%$ active non-DC rows and $4.8\times$ less storage than 7k Uniform 4DSH.
\end{itemize}
\endgroup

\section{Background}
\label{sec:background}

\subsection{Related Work}
\label{sec:related}

\textbf{Dynamic Gaussian appearance.}
Following decomposed dynamic radiance fields \citep{fang2022tineuvox,cao2023hexplane,fridovich2023kplanes,attal2023hyperreel},
dynamic Gaussian methods model time through persistent trajectories \citep{luiten2024dynamic}, deformation fields, or
time-varying primitives.  Deformable-3DGS deforms canonical geometry with a coordinate MLP
\citep{yang2024deformable3dgs}, whereas 4DGaussians and E-D3DGS also predict
time-conditioned appearance changes
\citep{wu2024fourdgaussians,bae2024ed3dgs}.  Explicit space--time formulations instead
slice 4D primitives, 4D rotors, or spatial--temporal--angular kernels, or interpolate keyframe parameters
\citep{yang2024rt4dgs,duan2024rotor,gao20257dgs,lee2024ex4dgs}.
Others replace explicit 4DSH with per-Gaussian features and shared view--time
decoders \citep{li2024spacetime,zhang2025mega}, or allocate a temporal branch
via a static--dynamic split \citep{wu2025swift4d}.  We keep the explicit angular--temporal basis and
verify band additions jointly.

\textbf{Compact and adaptive Gaussian appearance.}
Appearance redundancy has been addressed by changing the basis
or varying SH order.  Compact-3DGS and its dynamic extension replace per-Gaussian SH with a
grid-based neural field, learned primitive masks, and vector quantization
\citep{lee2024c3dgs,lee2024compact}; alternative bases use spherical-Gaussian lobes or
learnable Beta kernels \citep{chen2026megs2,liu2025ubs}.  Among methods
that retain SH, one fits all bands and truncates each Gaussian's
prefix by color variation and transmittance-weighted differences
\citep{papantonakis2024reducing}.  EfficientGS instead starts from DC and
raises angular order from weighted multi-view residuals
\citep{liu2024efficientgs}.  Rate--distortion optimization and Trick-GS
learn per-Gaussian band masks \citep{wang2024rdo,armagan2025trickgs}, while
StructGS uses structural cues for adaptive SH \citep{huang2025structgs}.
GauRep raises SH order once a Gaussian's current-order gradient norm
exceeds a threshold \citep{liu2025gaurep}.
RD4DGS applies learned angular-band masks to static and dynamic
Gaussians on an Ex4DGS backbone with time-invariant SH
\citep{lee2025temporal}.  Existing methods thus prune fitted bands
or grow SH order from scalar residuals or gradient norms, which reflect current
error without testing whether a new band reduces it consistently across views.
We instead activate bands only after verifying their joint rendering gain.

\subsection{Preliminaries: 4D Gaussian Splatting}
\label{sec:prelim}

In 4DGS~\citep{yang2024rt4dgs}, each primitive $G_i$ is parameterized by a
spacetime mean $(\boldsymbol\mu_{x,i},\mu_{t,i})\in\R^3\times\R$, a base
opacity, and a 4D rotation--scale factor $\mathbf M_i\in\R^{4\times 4}$
(the product of a 4D rotation and diagonal positive scales) defining the joint
covariance $\boldsymbol\Sigma_i=\mathbf M_i\mathbf M_i^\top
=\bigl[\begin{smallmatrix}\boldsymbol\Sigma_{xx,i}&\boldsymbol\sigma_{xt,i}\\
\boldsymbol\sigma_{xt,i}^\top&\sigma_{t,i}^2\end{smallmatrix}\bigr]$, with
spatial block $\boldsymbol\Sigma_{xx,i}\in\R^{3\times 3}$, space--time
cross-covariance $\boldsymbol\sigma_{xt,i}\in\R^3$, and marginal temporal
standard deviation $\sigma_{t,i}>0$. For an observation $s$ at timestamp $t_s$
with offset $\Delta t_{i,s}=\mu_{t,i}-t_s$, conditioning $G_i$ on $t=t_s$
multiplies its base opacity by the marginal temporal weight
$\exp\bigl(-\Delta t_{i,s}^2/(2\sigma_{t,i}^2)\bigr)$ and yields a conditional
3D Gaussian via the Schur complement of $\boldsymbol\Sigma_i$:
\begin{equation}
\boldsymbol\mu_{3\mathrm{D},i}(t_s)
=\boldsymbol\mu_{x,i}-\frac{\Delta t_{i,s}}{\sigma_{t,i}^2}\,\boldsymbol\sigma_{xt,i},
\qquad
\boldsymbol\Sigma_{3\mathrm{D},i}
=\boldsymbol\Sigma_{xx,i}-\frac{1}{\sigma_{t,i}^2}\,\boldsymbol\sigma_{xt,i}\boldsymbol\sigma_{xt,i}^\top.
\label{eq:prelim-slice}
\end{equation}
As in 3DGS~\citep{kerbl2023gaussians}, transforming
$(\boldsymbol\mu_{3\mathrm{D},i}(t_s),\boldsymbol\Sigma_{3\mathrm{D},i})$ to
camera coordinates and applying the local $2\times 3$ perspective Jacobian
produces a 2D image-plane covariance that determines pixel opacity
$\alpha_{i,p}^{(s)}$ for depth-ordered alpha compositing.

\begin{figure}[!t]
\centering
\includegraphics[width=\linewidth]{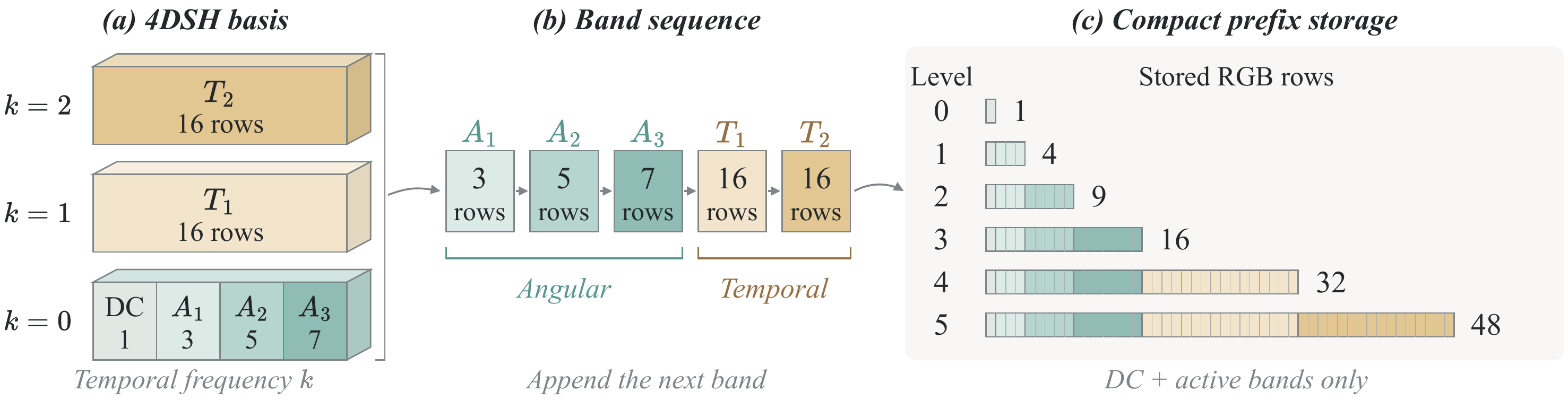}
\caption{\textbf{4DSH bands and per-Gaussian storage.}
(a) The 4DGS representation allocates 48 RGB coefficient rows to every
Gaussian. (b) The band sequence orders the 47 non-DC rows so
that appearance can grow from DC through angular and temporal bands. (c) Compact prefix
storage retains only DC and the active prefix and allocates space as
bands are activated.}
\label{fig:ladder}
\end{figure}

Each primitive's view- and time-dependent color is modeled by an explicit
four-dimensional spherical-harmonic (4DSH) expansion:
\begin{equation}
\mathbf c_i(\mathbf d_{i,s},t_s)=
\sum_{k=0}^{L_t}\cos\!\Big(\tfrac{2\pi k\,\Delta t_{i,s}}
{T_{\mathrm{seq}}}\Big)
\sum_{l=0}^{L}\sum_{m=-l}^{l}
\boldsymbol{\beta}_{i,k,l,m}Y_{lm}(\mathbf d_{i,s}),
\label{eq:fourdsh}
\end{equation}
where $\mathbf d_{i,s}$ is the viewing direction, $T_{\mathrm{seq}}$ is the
sequence duration, $Y_{lm}$ denotes the real SH basis, and
$\boldsymbol\beta_{i,k,l,m}\in\R^3$ is an RGB coefficient row.
An angular basis of degree $L$ uses $(L+1)^2$ rows, and adding $L_t$ temporal
cosine modes expands this count to $(L+1)^2(L_t+1)$. With $L{=}3$ and
$L_t{=}2$, the full basis grows from $16$ to $48$ RGB rows per Gaussian:
one view- and time-invariant DC row and $47$ higher-order non-DC rows (Fig.~\ref{fig:ladder}(a)).

\section{\methodname{}}
\label{sec:method}

\subsection{Prefix 4DSH Representation}
\label{sec:general}

Rather than assigning all $47$ non-DC rows to every primitive, we partition
them into five ordered appearance bands (Fig.~\ref{fig:ladder}):
\begin{equation}
[\,A_1,A_2,A_3,T_1,T_2\,],\qquad
(b_1,\ldots,b_5)=(3,5,7,16,16).
\label{eq:chain}
\end{equation}
Here $A_1$--$A_3$ progressively raise the static angular SH degree ($k{=}0$,
$l{=}1,2,3$), while $T_1$ and $T_2$ introduce the full angular blocks modulated
by temporal frequencies $k{=}1$ and $k{=}2$. Each Gaussian $G_i$ maintains an
active prefix level $\ell_i\in\{0,\ldots,5\}$ and stores only DC plus the first
$\sum_{j\leq\ell_i}b_j$ non-DC rows; inactive trailing bands are neither
allocated nor evaluated. This contiguous prefix layout enables compact prefix
storage (CPS) in memory and during rasterization (band-order and granularity
ablations are in Appendix~\ref{app:allocation-diagnostics}).

\begin{figure}[!t]
\centering
\includegraphics[width=\linewidth]{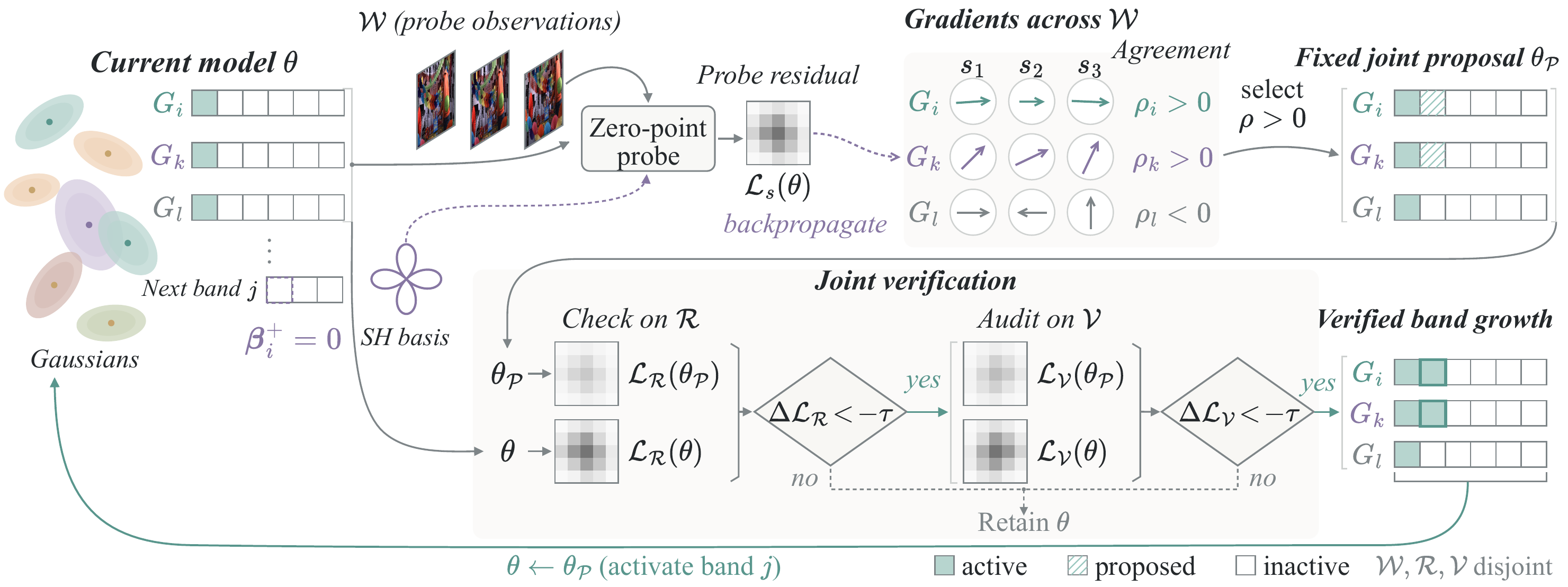}
\caption{\textbf{Verification-gated appearance growth in \methodname{}.}
Starting from model $\theta$, we probe candidate band $j$ at $\boldsymbol\beta_i^+{=}0$ on $\mathcal W$ without changing the rendered image.
Gaussians whose gradients agree across $\mathcal W$ ($\rho_i{>}0$) form a fixed joint proposal $\theta_{\mathcal P}$.
We then test $\theta_{\mathcal P}$ by joint rendering on two disjoint sets, $\mathcal R$ and $\mathcal V$, outside $\mathcal W$.
Band $j$ is activated only if both losses drop by more than $\tau$; otherwise $\theta$ is kept.}
\label{fig:method}
\end{figure}

Training initializes every Gaussian at DC ($\ell_i{=}0$) and periodically runs
allocation events alongside standard optimization (Fig.~\ref{fig:method}).
Each event draws three pairwise disjoint subsets of training view--time
observations: a probe window $\mathcal W$, a proposal-check set $\mathcal R$,
and an audit set $\mathcal V$. On $\mathcal W$, zero-point probing measures
each primitive's next-band loss gradient without altering the rendered image
(Sec.~\ref{sec:probe}), and cross-view gradient agreement forms a bounded
candidate update for one selected band. That fixed
joint update is committed only if full rendering reduces reconstruction loss on
both $\mathcal R$ and $\mathcal V$; otherwise the model is left unchanged
(Sec.~\ref{sec:audit}).

\subsection{Zero-Point Band Probing}
\label{sec:probe}

To assess whether a Gaussian $G_i$ with $\ell_i<5$ would benefit from its next
band without perturbing the current scene, we attach temporary probe
coefficients $\boldsymbol\beta_i^+\in\R^{b_{\ell_i+1}\times3}$ initialized to
zero. At $\boldsymbol\beta_i^+{=}\mathbf 0$, \kwemph{forward rendering reproduces the
current image exactly}, yet backpropagation yields a nonzero gradient whenever
the candidate basis aligns with the rendering residual. With current model
parameters $\theta$ frozen, one forward--backward pass per observation
$s\in\mathcal W$ evaluates the next-band gradients of all eligible Gaussians
simultaneously:
\begin{equation}
\mathbf{g}_i^{(s)}=\nabla_{\boldsymbol{\beta}_i^{+}}
\mathcal{L}_s(\theta;\boldsymbol\beta_i^+)\,\big|_{\boldsymbol{\beta}_i^{+}=0},
\label{eq:score}
\end{equation}
where $\mathcal L_s(\theta;\boldsymbol\beta_i^+)$ is the training
reconstruction loss $0.8\,\mathrm{L}_1+0.2\,(1-\mathrm{SSIM})$ under the
temporary extension and $\mathcal L_s(\theta;0)=\mathcal L_s(\theta)$.
Unlike a scalar pixel-error heuristic, $\mathbf g_i^{(s)}$ captures the exact
first-order sensitivity of $\mathcal L_s$ to the angular and temporal basis
functions of band $\ell_i+1$.

Unrolling Eq.~\eqref{eq:score} through alpha compositing shows how visibility
naturally weights each probe. Let $\hat{\mathbf C}_p^{(s)}\in\R^3$ denote the
rendered color at pixel $p$ and $\boldsymbol\phi_i^{+,(s)}\in\R^{b_{\ell_i+1}}$
stack the candidate band's basis values from Eq.~\eqref{eq:fourdsh}, which add
$(\boldsymbol\beta_i^+)^\top\boldsymbol\phi_i^{+,(s)}$ to $G_i$'s color. With
geometry and opacity fixed, the chain rule over unclamped pixel colors gives
\begin{equation}
\mathbf g_i^{(s)}=
\sum_p
\underbrace{\alpha_{i,p}^{(s)}
\prod_{i'\prec i}\bigl(1-\alpha_{i',p}^{(s)}\bigr)}_{w_{i,p}^{(s)}}
\boldsymbol\phi_i^{+,(s)}
\bigl(\nabla_{\hat{\mathbf C}_p^{(s)}}\mathcal L_s\bigr)^{\!\top}
\Big|_{\boldsymbol\beta_i^+=0},
\label{eq:blendweight}
\end{equation}
where $\alpha_{i,p}^{(s)}$ is the projected opacity of $G_i$ and
$i'\prec i$ indexes primitives in front of $G_i$ along the ray.
Each pixel contributes the outer product of the candidate basis and the
image-loss gradient, weighted by transmittance blending weight $w_{i,p}^{(s)}$.
Views in which $G_i$ is occluded ($w_{i,p}^{(s)}\approx0$) therefore contribute
negligible signal, whereas visible views weight the candidate basis in
proportion to $G_i$'s pixelwise rendering influence. Each probe
$\mathbf g_i^{(s)}$, however, captures only a single observation $s$.

\subsection{Agreement Proposal and Rendering Verification}
\label{sec:evidence}
\label{sec:audit}

\textbf{Multi-view gradient agreement.}
Given the per-observation probe gradients $\{\mathbf g_i^{(s)}\}_{s\in\mathcal W}$
from Sec.~\ref{sec:probe}, a large response in one view alone can stem from
transient occlusion errors or view-specific noise rather than consistent 4D
appearance structure. Before proposing updates, we therefore test whether
distinct observations in $\mathcal W$ pull the candidate band in compatible
directions. For any Gaussian $G_i$ visible in $m_i\geq2$ probe views with
nonzero gradient energy, we compute its normalized pairwise gradient agreement
(Appendix~\ref{app:coherence}):
\begin{equation}
\rho_i=\frac{2\sum_{s<s'}
\big\langle\mathbf g_i^{(s)},\mathbf g_i^{(s')}\big\rangle_F}
{(m_i-1)\sum_{s\in\mathcal W}\|\mathbf g_i^{(s)}\|_F^2}
\in[-1,1],
\label{eq:coherence}
\end{equation}
where $s,s'\in\mathcal W$. A positive inner product indicates that, to first
order, stepping along observation $s$'s negative gradient also lowers the loss
on observation $s'$. At each event, we select the least-tested eligible band
$j\in\{1,\ldots,5\}$ and gather all primitives at level $\ell_i=j-1$ whose
probe gradients agree across views, forming the candidate set
$\mathcal P=\{i\mid \ell_i=j-1,\ \rho_i>0\}$.

For each $i\in\mathcal P$, let
$\bar{\mathbf g}_i=|\mathcal W|^{-1}\sum_{s\in\mathcal W}\mathbf g_i^{(s)}$ be
the mean probe gradient. We construct a bounded initial step along
$-\bar{\mathbf g}_i$ whose magnitude scales with agreement up to radius $r$:
\begin{equation}
\Delta\boldsymbol\beta_i^+=-r
\sqrt{\operatorname{clamp}(\rho_i,0,1)}\,
\frac{\bar{\mathbf g}_i}{\|\bar{\mathbf g}_i\|_F},
\label{eq:virtualupdate}
\end{equation}
which directly specifies the candidate coefficients for band $j$ since probing
is centered at zero (settings in Appendix~\ref{app:impl}).

\textbf{Joint rendering verification.}
Although $(\mathcal P,\{\Delta\boldsymbol\beta_i^+\}_{i\in\mathcal P})$ defines
a local descent direction on $\mathcal W$ for each selected primitive,
applying finite steps simultaneously introduces cross-primitive coupling
wherever Gaussians overlap in screen space or within SSIM windows
(Appendix~\ref{app:verification}), and those steps are estimated on
$\mathcal W$ itself. To guard against both compositing
interference and probe-window overfitting, we form the candidate model
$\theta_{\mathcal P}$ by appending $\Delta\boldsymbol\beta_i^+$ to $\theta$ for
all $i\in\mathcal P$ (leaving existing parameters unchanged) and test it via
full joint rendering on disjoint observations outside $\mathcal W$.

Let $\mathcal L_{\mathcal D}(\theta)$ denote the mean reconstruction loss over
an observation set $\mathcal D$, and write the joint loss change as
\begin{equation}
\Delta\mathcal L_{\mathcal D}
=\mathcal L_{\mathcal D}(\theta_{\mathcal P})-\mathcal L_{\mathcal D}(\theta),
\qquad \mathcal D\in\{\mathcal R,\mathcal V\},
\label{eq:verification-change}
\end{equation}
where $\Delta\mathcal L_{\mathcal D}<0$ indicates lower reconstruction error.
We evaluate $\Delta\mathcal L_{\mathcal R}$ on the proposal-check set
$\mathcal R$ first, and render the audit set $\mathcal V$ only if the first
check passes, avoiding unnecessary renders on rejected proposals. With relative
margin $\tau_{\mathrm{rel}}\geq0$ and threshold
$\tau_{\mathcal D}=\tau_{\mathrm{rel}}\mathcal L_{\mathcal D}(\theta)$, band
$j$ is activated only when \kwemph{both disjoint sets confirm a sufficient loss drop}:
\begin{equation}
\theta^{\mathrm{new}}=
\begin{cases}
\theta_{\mathcal P}, &
\Delta\mathcal L_{\mathcal R}<-\tau_{\mathcal R}
\land\Delta\mathcal L_{\mathcal V}<-\tau_{\mathcal V},\\
\theta, & \text{otherwise}.
\end{cases}
\label{eq:promotion}
\end{equation}
Upon acceptance, CPS appends band $j$ with initial coefficients
$\Delta\boldsymbol\beta_i^+$ and increments $\ell_i\gets\ell_i+1$ for every
$i\in\mathcal P$, after which standard joint optimization of geometry and
active appearance resumes (Algorithm~\ref{alg:occamsplat}).

\subsection{Prefix Evaluation and Factorized 4D Slicing}
\label{sec:rasterizer}

\begingroup
\emergencystretch=2em
\setlength{\intextsep}{2pt}
\setlength{\columnsep}{8pt}
\begin{wrapfigure}{r}{0.50\textwidth}
\centering
\includegraphics[width=\linewidth]{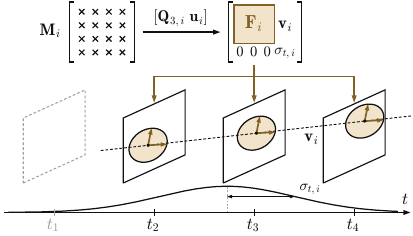}
\caption{\textbf{Factorized multi-view 4D conditioning.}
A Householder reflection (Appendix~\ref{app:householder-slice}) extracts the time-invariant spatial factor $\mathbf F_i$ and drift vector $\mathbf v_i$ from $G_i$'s 4D rotation--scale factor $\mathbf M_i$. A multi-view pass computes $\mathbf F_i$ once and reuses it across active views ($t_2$--$t_4$); inactive views ($t_1$) are skipped.}
\label{fig:rasterizer}
\end{wrapfigure}
\textbf{Compact prefix evaluation.}
To turn selective band activation (Sec.~\ref{sec:general}) into actual compute and memory savings, inactive trailing bands are omitted rather than zero-masked.
For a Gaussian $G_i$ at prefix level $\ell_i$ with $K_i=\sum_{j\leq\ell_i}b_j$ active non-DC rows, truncating Eq.~\eqref{eq:fourdsh} at band $\ell_i$ matches a zero-padded 47-row basis while evaluating only active terms: DC-only Gaussians ($\ell_i{=}0$) use their constant base color directly, levels $1\leq\ell_i\leq 3$ evaluate only static angular SH, and levels $\ell_i\geq 4$ add the active temporal cosine bands.
CPS stores these active rows across Gaussians in one contiguous array $\mathbf B_{\mathrm{act}}$ indexed by row offsets $o_i$, alongside the DC rows and prefix levels $\ell_i$ (Fig.~\ref{fig:ladder}(c)).
Both forward color evaluation on $\mathbf B_{\mathrm{act}}[o_i\,{:}\,o_i+K_i]$ and backpropagation therefore scale with the active row total $\sum_i K_i$ rather than all $47$ non-DC rows per Gaussian.
\par
\ifnum\value{WF@wrappedlines}>1
  \vspace{\the\numexpr\value{WF@wrappedlines}-1\relax\baselineskip}
\fi
\WFclear

\textbf{Factorized 4D slicing.}
Across a batch of view--time observations, any Gaussian whose marginal temporal weight from Sec.~\ref{sec:prelim} falls below the visibility cutoff ($0.05$, Appendix~\ref{app:impl}) at all queried timestamps contributes negligible opacity and is skipped before 3D slicing ($t_1$ in Fig.~\ref{fig:rasterizer}).
For surviving Gaussians, computing $\boldsymbol\Sigma_{3\mathrm{D},i}$ via the Schur complement in Eq.~\eqref{eq:prelim-slice} forms $\boldsymbol\Sigma_{xx,i}$ and subtracts $\sigma_{t,i}^{-2}\boldsymbol\sigma_{xt,i}\boldsymbol\sigma_{xt,i}^\top$; when a moving Gaussian travels much farther over time than its 3D spatial scale, these two outer products nearly match and subtracting them loses precision.
Instead, a Householder reflection completes the normalized temporal row $\mathbf u_i$ of $\mathbf M_i$ with three orthonormal columns $\mathbf Q_{3,i}\perp\mathbf u_i$ to form an orthogonal matrix $[\,\mathbf Q_{3,i}\;\;\mathbf u_i\,]$ (Appendix~\ref{app:householder-slice}):
\begin{equation}
\mathbf M_i\,[\,\mathbf Q_{3,i}\;\;\mathbf u_i\,]
=\begin{bmatrix}\mathbf F_i & \mathbf v_i \\ \mathbf 0^\top & \sigma_{t,i}\end{bmatrix},
\qquad
\boldsymbol\mu_{3\mathrm{D},i}(t_s)
=\boldsymbol\mu_{x,i}-\frac{\Delta t_{i,s}}{\sigma_{t,i}}\,\mathbf v_i,
\qquad
\boldsymbol\Sigma_{3\mathrm{D},i}
=\mathbf F_i\mathbf F_i^\top,
\label{eq:householder-slice}
\end{equation}
extracting the spatial drift vector $\mathbf v_i\in\R^3$ and 3D spatial factor $\mathbf F_i\in\R^{3\times 3}$ without outer-product subtraction.
Unlike $\boldsymbol\mu_{3\mathrm{D},i}(t_s)$, both $\mathbf F_i$ and $\mathbf v_i$ are independent of the camera and timestamp, so \kwemph{each surviving primitive is factorized once and shared across all active observations} in the batch (Fig.~\ref{fig:rasterizer}).
Projecting $\mathbf F_i$ with each active view's $2\times 3$ perspective Jacobian (Sec.~\ref{sec:prelim}) likewise yields a $2\times 3$ 2D splat factor whose row inner products and squared cross-product norm give the 2D covariance and its determinant without subtraction.
\endgroup

\section{Experiments}
\label{sec:experiments}

\subsection{Experimental Setup}
\label{sec:impl}

\textbf{Datasets and metrics.}  Main comparisons use 6 Neural 3D Video
(N3DV) scenes \citep{li2022neural3dvideo} at $1352\times1014$ ($1/2$ resolution), with all
300 frames of \texttt{cam00} held out.  Transfer tests cover 3 MeetRoom \citep{li2022streamrf}, 5 Technicolor
light-field \citep{sabater2017dataset}, and 2 VRU Basketball
\citep{wu2025swift4d} scenes (dataset protocols in Appendices~\ref{app:meetroom}--\ref{app:vru}). We report scene-averaged PSNR, DSSIM,
AlexNet LPIPS, FPS, model size,
training time, and the active non-DC-row share.

\begin{table}[!b]
\centering
\caption{\textbf{Quantitative results on N3DV.}
Sizes (MB, $10^6$\,bytes) are uncompressed for ours and Uniform 4DSH; $^{c}$ denotes
compressed storage.
$^{*}$Official code or released checkpoints evaluated on our hardware (Appendix~\ref{app:detailed}).
$^{\dagger}$Per 50-frame model. $^{\ddagger}$Reported in the original paper.
Evaluation protocols and per-scene results are in Appendices~\ref{app:impl} and~\ref{app:detailed}.}
\label{tab:n3dv}
\footnotesize
\setlength{\tabcolsep}{2.1pt}
\renewcommand{\arraystretch}{1.08}
\begin{tabular*}{\linewidth}{@{\extracolsep{\fill}}lllllrrr>{\columncolor{white}[\tabcolsep][0pt]}r@{}}
\toprule
& \multicolumn{4}{c}{Reconstruction quality}
& \multicolumn{4}{c}{Efficiency} \\
\cmidrule(lr){2-5}\cmidrule(l){6-9}
Method & PSNR$\uparrow$ & DSSIM$_1\downarrow$ & DSSIM$_2\downarrow$ &
LPIPS$\downarrow$ & FPS$\uparrow$ & Size & \#GS$\downarrow$ & Train$\downarrow$ \\
\midrule
\multicolumn{9}{@{}l@{}}{\textit{Reported in the original papers}} \\
STG \citep{li2024spacetime} & \rankcell{3}{32.05} & \rankcell{2}{0.026} & \rankcell{1}{0.014} & \rankcell{2}{0.044} & 140 & 200 & 0.22M$^{\dagger}$ & 5\,h \\
RD4DGS-L6 \citep{lee2025temporal} & 29.66 & 0.034 & -- & 0.069 & 101 & $11^{c}$ & -- & ${\sim}2$\,h \\
MEGA \citep{zhang2025mega} & 31.49 & 0.029 & 0.017 & 0.057 & 77 & $25^{c}$ & -- & -- \\
\midrule
\multicolumn{9}{@{}l@{}}{\textit{Standardized evaluation}} \\
4DGaussians$^{*}$ \citep{wu2024fourdgaussians} & 31.59 & 0.033 & 0.017 & 0.056 & 110 & 41 & 0.12M & 34\,m \\
E-D3DGS$^{*}$ \citep{bae2024ed3dgs} & 32.04$^{\ddagger}$ & \rankcell{1}{0.024$^{\ddagger}$} & -- & -- & 74 & 35$^{\ddagger}$ & -- & 1.9\,h$^{\ddagger}$ \\
Swift4D$^{*}$ \citep{wu2025swift4d} & \rankcell{2}{32.19} & 0.030 & \rankcell{2}{0.015} & \rankcell{1}{0.043} & 100 & 146 & 0.31M & \rankcell{3}{29\,m} \\
4DGS$^{*}$ \citep{yang2024rt4dgs} & 30.15 & 0.031 & 0.017 & 0.049 & 81 & 2315 & 3.51M & 5.1\,h \\
Ex4DGS$^{*}$ \citep{lee2024ex4dgs} & 31.53 & 0.034 & 0.018 & 0.060 & 82 & 121 & 0.27M & 0.6\,h$^{\ddagger}$ \\
Mango-GS$^{*}$ \citep{huang2026mangogs} & 28.55 & 0.051 & 0.030 & 0.077 & 79 & 113 & 0.37M & -- \\
\midrule
Uniform 4DSH (30k) & 31.68 & 0.033 & 0.018 & 0.047 & \rankcell{3}{312} & 714 & 1.11M & 49\,m \\
Uniform 4DSH (7k) & 31.48 & 0.031 & \rankcell{3}{0.016} & 0.049 & \rankcell{2}{395} & 342 & 0.53M & \rankcell{2}{5.9\,m} \\
\textbf{\methodname{}} (7k) & \rankcell{1}{32.34} & \rankcell{3}{0.028} & \rankcell{2}{0.015} & \rankcell{3}{0.046} & \rankcell{1}{3387} & 71 & 0.60M & \rankcell{1}{1.4\,m} \\
\bottomrule
\end{tabular*}
\end{table}

\textbf{Implementation.} \methodname{} and our Uniform 4DSH baseline both build on the 4DGS representation~\citep{yang2024rt4dgs} with scheduled multi-view consistency final pruning~\citep{ren2026fastgs} for 7k iterations on the same sequence of training views. Uniform 4DSH retains the baseline training implementation, progressively activating the full 4DSH basis for all Gaussians and slicing the 4D model per frame in PyTorch into the 3D FastGS rasterizer at render time. \methodname{} allocates bands individually and implements Sec.~\ref{sec:rasterizer} in a fused 4D rasterizer (implementation and training recipe details in Appendix~\ref{app:impl}). Allocation
events run every 80 iterations from iteration 570 to 3210 (34 events), with
proposal radius $r=0.05$.
Each event samples $|\mathcal W|=8$ probe, $|\mathcal R|=2$ proposal-check,
and $|\mathcal V|=2$ audit training observations without replacement,
making the sets pairwise disjoint. Both checks use $\tau_{\mathrm{rel}}=10^{-4}$,
with $\tau_{\mathcal D}=10^{-4}\mathcal L_{\mathcal D}(\theta)$.
All experiments and baseline reproductions run on a single RTX~4090 (evaluation protocols in Appendix~\ref{app:impl}).

\subsection{Main Results}
\label{sec:n3dv}
\textbf{Quantitative evaluation.}
On N3DV, \methodname{} reaches
a mean $3387$ FPS (Table~\ref{tab:n3dv}),
$8.57\times$ the 7k Uniform 4DSH and
$30.8$--$45.8\times$ the six baselines run with their official code.
After the same 7k iterations, it gains $0.86$\,dB over Uniform 4DSH with
$6.4\%$ of non-DC rows active, $71$ versus $342$\,MB and $1.4$ versus
$5.9$\,min of training; over the 30k Uniform 4DSH run, it gains $0.66$\,dB
with $10.1\times$ less storage and $35\times$ shorter training. Compared
with Swift4D, ours has a higher mean PSNR ($32.34$ vs.\ $32.19$\,dB) and
shorter training ($1.4$ vs.\ $29$\,min), but a higher LPIPS ($0.046$ vs.\
$0.043$).
\begin{table}[!t]
\centering
\caption{\textbf{Standardized multi-dataset comparison.}
$^{*}$Official code or released checkpoints evaluated under identical data preparation, adding 3DGStream \citep{sun2024threedgstream}, QUEEN-s \citep{girish2024queen}, and 4D Scaffold-GS \citep{cho2026scaffold}.
Full-sequence sizes are in MB ($^{c}$: compressed).
Shading ranks rows within MeetRoom and Technicolor; literature-reported rows, DSSIM, and dataset protocols are in Appendices~\ref{app:meetroom}--\ref{app:vru}.}
\label{tab:transfer-main}
\scriptsize
\renewcommand{\arraystretch}{1.08}
\begin{minipage}[t]{0.485\linewidth}
\centering
\setlength{\tabcolsep}{2.3pt}
\begin{tabular*}{\linewidth}[t]{@{\extracolsep{\fill}}lrrrr>{\columncolor{white}[\tabcolsep][0pt]}r@{}}
\toprule
Method & PSNR$\uparrow$ & LPIPS$\downarrow$ & FPS$\uparrow$ & Size & Train$\downarrow$ \\
\midrule
\multicolumn{6}{@{}l@{}}{\textit{MeetRoom}} \\
3DGStream$^{*}$ & 30.50 & 0.050 & 278 & 1261 & 34\,m \\
QUEEN-s$^{*}$ & 30.65 & 0.049 & \rankcell{3}{526} & $181^{c}$ & 23\,m \\
Swift4D$^{*}$ & \rankcell{3}{31.09} & \rankcell{2}{0.043} & 128 & 55 & \rankcell{3}{17\,m} \\
Uniform 4DSH (7k) & \rankcell{2}{31.55} & \rankcell{3}{0.044} & \rankcell{2}{557} & 252 & \rankcell{2}{4.1\,m} \\
\textbf{\methodname{}} (7k) & \rankcell{1}{32.32} & \rankcell{1}{0.042} & \rankcell{1}{4786} & 46 & \rankcell{1}{0.9\,m} \\
\midrule
\multicolumn{6}{@{}l@{}}{\textit{VRU Basketball}} \\
Uniform 4DSH (10k) & 28.96 & \textbf{0.062} & 186 & 552 & 11.8\,m \\
\textbf{\methodname{}} (7k) & \textbf{29.18} & 0.080 & \textbf{2205} & \textbf{88} & \textbf{2.0\,m} \\
\bottomrule
\end{tabular*}
\end{minipage}\hfill
\begin{minipage}[t]{0.495\linewidth}
\centering
\setlength{\tabcolsep}{2.2pt}
\begin{tabular*}{\linewidth}[t]{@{\extracolsep{\fill}}lrrrr>{\columncolor{white}[\tabcolsep][0pt]}r@{}}
\toprule
Method & PSNR$\uparrow$ & LPIPS$\downarrow$ & FPS$\uparrow$ & Size & Train$\downarrow$ \\
\midrule
\multicolumn{6}{@{}l@{}}{\textit{Technicolor}} \\
STG$^{*}$ & 33.49 & 0.085 & \rankcell{3}{203} & 59 & \rankcell{3}{59\,m} \\
CEM-4DGS$^{*}$ & \rankcell{2}{34.04} & \rankcell{3}{0.081} & 49 & 185 & 3.8\,h \\
RD4DGS-L6$^{*}$ & 32.10 & 0.101 & 153 & $20^{c}$ & 3.0\,h \\
Ex4DGS$^{*}$ & 33.58 & 0.085 & 124 & 165 & 2.3\,h \\
4D Scaffold-GS$^{*}$ & \rankcell{1}{34.05} & \rankcell{1}{0.069} & 40 & 385 & 3.5\,h \\
Uniform 4DSH (15k) & 32.71 & 0.086 & \rankcell{2}{296} & 399 & \rankcell{2}{18.1\,m} \\
\textbf{\methodname{}} (20k) & \rankcell{3}{33.79} & \rankcell{2}{0.072} & \rankcell{1}{2034} & 211 & \rankcell{1}{7.6\,m} \\
\bottomrule
\end{tabular*}
\end{minipage}
\end{table}

With the same allocator hyperparameters, \methodname{} transfers across MeetRoom, Technicolor, and VRU Basketball under standardized evaluation (Table~\ref{tab:transfer-main}; full tables in Appendices~\ref{app:meetroom}--\ref{app:vru}). On MeetRoom, using the 7k N3DV recipe unchanged, it leads every quality metric ($32.32$\,dB PSNR, $0.042$ LPIPS), renders at $4786$ FPS, and produces the smallest standardized model at $46$\,MB with $3.8\%$ of non-DC rows active. On Technicolor, only 4D Scaffold-GS$^*$ \citep{cho2026scaffold} and CEM-4DGS$^*$ \citep{kang2025cem4dgs} reach higher PSNR ($34.05$ and $34.04$ vs.\ $33.79$\,dB), at the cost of $27.8$--$30.3\times$ longer training and $40$--$49$ versus $2034$ FPS; \methodname{} improves over Uniform 4DSH by $1.08$\,dB while cutting storage by $47\%$. On VRU Basketball, it reaches $29.18$ versus $28.96$\,dB PSNR at $88$ versus $552$\,MB and $2205$ versus $186$ FPS.

\begin{figure}[!ht]
\centering
\includegraphics[width=\linewidth]{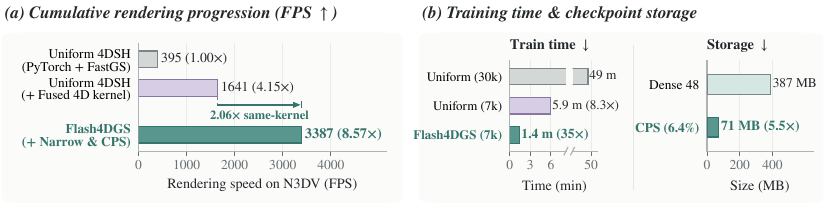}
\caption{\textbf{Efficiency breakdown on N3DV.}
(a)~Cumulative 7k rendering progression from PyTorch-sliced Uniform 4DSH to \methodname{} on our fused \texttt{forward-only} 4D rasterizer.
(b)~Training-time reduction from 30k and 7k Uniform 4DSH to \methodname{}, alongside 7k checkpoint-storage compression.}
\label{fig:fps-breakdown}
\end{figure}

\textbf{Efficiency breakdown.}
Although \methodname{} stores slightly more Gaussians on N3DV than 7k Uniform 4DSH ($0.60\mathrm{M}$ vs.\ $0.53\mathrm{M}$), it renders $8.57\times$ faster by combining our fused 4D rasterizer with the learned compact representation (Fig.~\ref{fig:fps-breakdown}(a)). Slicing Uniform 4DSH per frame in PyTorch and evaluating all 48 4DSH rows in 3D FastGS renders at $395$ FPS; fusing 4D slicing and 4DSH evaluation into the rasterizer raises Uniform 4DSH to $1561$ FPS, and running the \texttt{forward-only} path without \texttt{autograd} reaches $1641$ FPS. On this same \texttt{forward-only} rasterizer, \methodname{} still renders $2.06\times$ faster on N3DV at $3387$ FPS, and $1.61$--$1.84\times$ faster on MeetRoom, Technicolor, and VRU Basketball ($4786$ vs.\ $2598$, $2034$ vs.\ $1265$, and $2205$ vs.\ $1236$ FPS). Isolating the two representation factors on N3DV shows that narrower temporal support reduces per-frame active Gaussians for a $1.46\times$ gain ($1632$ to $2383$ FPS when all 47 non-DC rows are evaluated), while skipping the $93.6\%$ inactive non-DC rows in CPS adds another $1.42\times$ speedup to $3387$ FPS without changing rendered colors and compresses storage $5.5\times$ from $387$\,MB dense to $71$\,MB (Fig.~\ref{fig:fps-breakdown}(b)). Training time likewise drops from $49$\,min for 30k Uniform 4DSH to $5.9$\,min under the 7k schedule ($8.3\times$), and to $1.4$\,min with our fused active-prefix training ($4.2\times$ faster at 7k, $35\times$ overall).

\begin{figure}[!t]
\centering
\includegraphics[width=\linewidth]{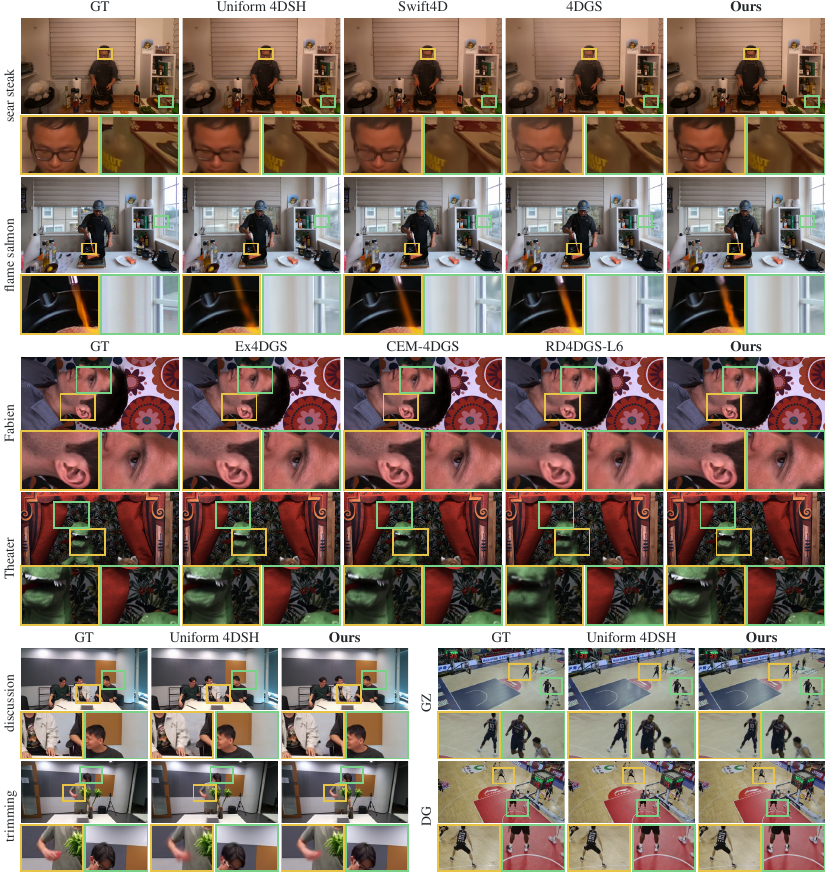}
\caption{\textbf{Qualitative comparison on N3DV (top), Technicolor (middle), MeetRoom (bottom left), and VRU Basketball (bottom right).}
The crops under each image enlarge its yellow and green boxes; \methodname{} keeps finer textures and sharper boundaries.}
\label{fig:qualitative}
\end{figure}

\textbf{Qualitative evaluation.}
\methodname{} recovers fine textures more faithfully
(Fig.~\ref{fig:qualitative}). For example, it keeps the cook's glasses sharp
in ``sear steak'', where Uniform 4DSH doubles their rims and Swift4D and 4DGS blur them
(window PSNR $33.52$\,dB vs.\ $30.65$, $30.38$, and $25.11$\,dB). It also preserves sharper boundaries, as in
``Theater'', where the puppet's teeth remain distinct while Ex4DGS,
CEM-4DGS \citep{kang2025cem4dgs}, and RD4DGS-L6 blur or smear them, and in ``flame salmon'', where it keeps the
window mullions sharp and the torch flame whole, while Uniform 4DSH misplaces the flame and Swift4D renders only a thin, faint jet
($24.16$ vs.\ $20.10$--$22.64$\,dB).
Uniform 4DSH can also add appearance that is not in the scene: it smears the white sleeve of the middle person
across the wall in MeetRoom ``discussion'' ($23.70$ vs.\ $27.72$\,dB for \methodname{}). On VRU Basketball, it blurs the players' moving arms and hands.
The full basis lets Uniform 4DSH overfit view- and time-specific residuals, whereas \methodname{} activates a band
only after its joint update passes rendering verification.

\Needspace{12\baselineskip}
\subsection{Allocation Quality and Learned Structure}
\label{sec:component-ablations}
\label{sec:mechanism-exp}
\label{sec:separation}

\begingroup
\emergencystretch=2.5em
\setlength{\intextsep}{0pt}
\setlength{\columnsep}{8pt}
\begin{wraptable}{r}{0.50\textwidth}
\emergencystretch=2em
\centering
\small
\caption{\textbf{Adaptive-SH comparison on N3DV.}
$B/B^\star$: active non-DC-row count relative to the reference.}
\label{tab:adaptive-sh-protocol}
\setlength{\tabcolsep}{2pt}
\renewcommand{\arraystretch}{1.08}
\begin{tabular*}{\linewidth}{@{\extracolsep{\fill}}lrrr@{}}
\toprule
Allocator & $B/B^\star$ & PSNR$\uparrow$ & LPIPS$\downarrow$ \\
\midrule
EfficientGS-style growth & {1.006} & {31.78} & {0.049} \\
Learned band masks & {0.997} & {31.85} & {0.046} \\
\methodname{} & {1.000} & {32.20} & {0.044} \\
\bottomrule
\end{tabular*}
\par
\end{wraptable}
\textbf{Adaptive-SH allocation.}
We compare two allocator adaptations on a shared 4DGS backbone with the
same five appearance bands, matching elapsed time and final active
non-DC-row counts. EfficientGS-style
growth selects band additions by compositing-weighted residual
ranking~\citep{liu2024efficientgs}, while learned band masks optimize
independent activations with a row-weighted sparsity
penalty~\citep{wang2024rdo,lee2025temporal}.
\methodname{} achieves PSNR gains of $0.42$\,dB over residual-ranked growth
and $0.35$\,dB over learned masks, with lower LPIPS than both
(Table~\ref{tab:adaptive-sh-protocol}).
Appendix~\ref{app:adaptive-sh-ablation} details the adaptations and
budget-matching procedure, while Appendix~\ref{app:component-ablations}
(Table~\ref{tab:component-ablations}) ablates verification, step scaling, and
agreement filtering.
\par
\ifnum\value{WF@wrappedlines}>1
  \vspace{\the\numexpr\value{WF@wrappedlines}-1\relax\baselineskip}
\fi
\WFclear
\endgroup

\begin{figure}[!ht]
\centering
\includegraphics[width=0.92\linewidth]{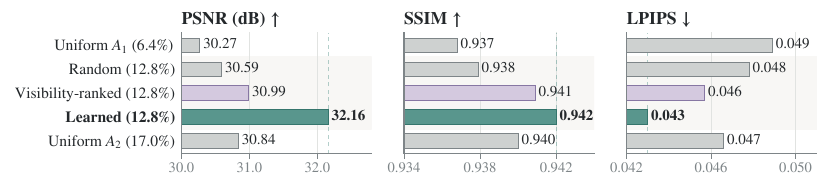}
\caption{\textbf{Learned capacity placement improves reconstruction quality.}
Bars show N3DV means after the same appearance refit on shared fixed geometry.
Random, visibility-ranked, and learned maps share a capacity-level
distribution; percentages denote active non-DC-row shares.}
\label{fig:allocation-controls}
\end{figure}

\FloatBarrier

\begingroup
\emergencystretch=2.5em
\setlength{\columnsep}{8pt}
\setlength{\intextsep}{0pt}
\textbf{Where appearance capacity is allocated.}
We compare the learned map with random and visibility-ranked
reassignments that preserve its capacity-level distribution and total
non-DC-row count. All three refit appearance for 3k iterations from
shared DC and zero-initialized non-DC coefficients, with geometry,
motion, opacity, and topology fixed. Random reassignment lowers quality,
and visibility ranking recovers only part of the loss
(Fig.~\ref{fig:allocation-controls}). The learned map also outperforms
uniform $A_2$ with fewer coefficients, demonstrating gains beyond
sparsity and visibility ranking.

\Needspace{11\baselineskip}
\begin{wrapfigure}{r}{0.46\textwidth}
\centering
\includegraphics[width=\linewidth]{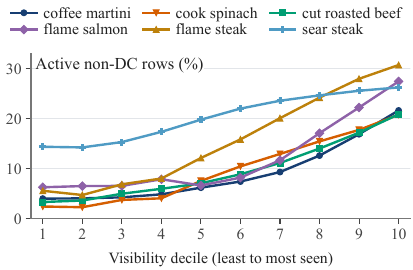}
\caption{\textbf{Capacity and visibility.}
Mean active non-DC row share generally rises with visibility.}
\label{fig:occlusion}
\end{wrapfigure}
\textbf{Learned allocation patterns.}
Active appearance capacity rises steadily with a primitive's cumulative
visibility across training views (Fig.~\ref{fig:occlusion}), consistent with
transmittance weights scaling pixelwise probe gradients
(Eq.~\eqref{eq:blendweight}) before agreement and joint verification filter
candidates. In contrast, \kwemph{motion alone barely separates capacity demand}:
grouping trained Gaussians by center displacement over their temporal support
yields nearly identical active non-DC shares for low-motion and moving
primitives ($12.8\%$ vs.\ $12.9\%$), with only the top displacement decile
drawing higher capacity ($17.7\%$ vs.\ $12.2\%$ for the remaining $90\%$;
Appendix Table~\ref{tab:structure}(a)).
\par
\ifnum\value{WF@wrappedlines}>1
  \vspace{\the\numexpr\value{WF@wrappedlines}-1\relax\baselineskip}
\fi
\WFclear
\endgroup
\FloatBarrier

\Needspace{5\baselineskip}
\section{Conclusion}
\label{sec:conclusion}

Our results show that the memory and speed bottlenecks of explicit
angular--temporal appearance in dynamic Gaussian splatting stem not from the
explicit basis itself, but from allocating it uniformly across primitives.
Assigning full 4DSH capacity indiscriminately inflates storage and computation
while allowing higher-order terms to overfit view- and time-specific residuals.
Growing appearance from base color through zero-point probing, multi-view
gradient agreement, and disjoint joint-rendering verification instead retains a
purely explicit, decoder-free representation that improves novel-view fidelity
while activating only a small fraction of higher-order coefficients.

More broadly, indirect cues such as primitive motion, visibility, or scalar
residual magnitude do not reliably allocate parameters that interact through
alpha compositing; new capacity is better admitted by testing its joint
rendering gain on disjoint observations. Keeping active bands in contiguous
prefixes lets compact prefix storage and fused 4D slicing translate skipped
basis rows directly into faster training and rendering across multi-view
benchmarks and motion backbones. Because appearance verification takes current
spatial trajectories as given (Appendix~\ref{sec:limitations}), extending the
same verification rule to jointly adapt geometry, motion, and appearance under
sparse or monocular views is a natural direction for future work.
\par

\clearpage
\setlength{\parskip}{.5pc}
\subsection*{Acknowledgements}
This work was supported by the UKRI MyWorld Strength in Places Program (SIPF00006/1), the EPSRC ECR International Collaboration Grants (EP/Y002490/1), and the EPSRC New Investigator Award (UKRI241).

\subsection*{AI Use Statement}
We used generative AI tools to edit the manuscript for readability and to help implement part of the code. All AI-assisted text and code were reviewed and verified by the authors. We take responsibility for the final content of this work.

\subsection*{Reproducibility Statement}
The training algorithm and derivations are in Appendix~\ref{app:method};
implementation settings and extended experiments are in
Appendix~\ref{sec:extended}.
All datasets are public. Our source code (including the rendering kernels,
allocator, and training and evaluation scripts) and pretrained weights are
available at \url{https://github.com/BinCVER/Flash4DGS}.

{\emergencystretch=1.5em
\bibliography{references}}
\bibliographystyle{iclr2027_conference}

\clearpage
\appendix
\setlength{\parskip}{4pt plus 1pt minus 1pt}
\makeatletter
\let\appendix@makecaption\@makecaption
\long\def\@makecaption#1#2{%
  \begingroup\small\appendix@makecaption{#1}{#2}\endgroup}
\makeatother

\section{Additional Related Work}
\label{app:related}

Several methods use rendering signals to guide densification and pruning.
AbsGS reduces cancellation of positional gradients \citep{ye2024absgs},
Pixel-GS weights view contributions by Gaussian pixel coverage
\citep{zhang2024pixelgs}, and DC4GS uses the directional consistency of
pixelwise positional gradients to guide splitting and child placement
\citep{jeong2025dc4gs}.  Multi-view reconstruction errors, depth priors, and semantic cues also guide
densification and sparse-view splatting
\citep{ren2026fastgs,caldeira2026geometry,lu2026hdgs,jiang2025semantic}.  SADGS compares projected Gaussian scales
with image frequencies to guide anisotropic splitting \citep{lyu2026sadgs}.
Sensitivity-based and adaptive pruning or partitioning schemes trim redundant
primitives across compact and large-scale scenes
\citep{hanson2025pup,wang2026oceanxl,wang2026prune}, while 3DGS-MCMC couples stochastic
sampling with primitive relocation \citep{kheradmand2024mcmc}.  These
methods target spatial primitives or geometric priors, whereas our allocator
controls appearance capacity.

Appearance compression and dynamic representations reduce redundancy in
complementary ways.  LightGaussian prunes, distills SH to a lower degree,
and quantizes \citep{fan2024lightgaussian}.  EAGLES learns quantized latent
attributes, including non-DC SH coefficients \citep{girish2024eagles}, and
C3DGS uses sensitivity-aware codebooks with quantization-aware fine-tuning
\citep{niedermayr2024compressed}.  LocoGS shares attributes through spatial
fields and learns SH-degree masks whose cumulative products form contiguous
prefixes \citep{shin2025locogs}, while medium-aware formulations decouple
appearance restoration and 3D representation in scattering scenes
\citep{jiang2025rusplatting,huang2025restoration,huang2026visual}.  In dynamic scenes, LocalDyGS decodes
temporal Gaussians from static features and a shared dynamic residual field
\citep{wu2025localdygs}.  TED-4DGS entropy-codes attributes and learns a per-anchor
temporal activation on top of a shared deformation bank
\citep{ho2026ted4dgs}; its canonical color is time-invariant, and
the activation controls when anchors contribute.  FreeTimeGS gives each
primitive its own temporal center, velocity, and temporal opacity while
retaining directional SH for color \citep{wang2025freetimegs}.

In Gaussian splatting, GauRep grows the angular SH order of each
Gaussian on static scenes, raising it when the accumulated gradient norm of
the current-order coefficients exceeds a fixed threshold
\citep{liu2025gaurep}. We instead probe the inactive candidate band, select
candidates by agreement across observations rather than gradient magnitude,
and verify their joint update on disjoint observations before activation.

Gradient-guided capacity growth has also been studied in neural networks.
GradMax initializes added neurons to
preserve the network output while maximizing new-weight gradients through
an SVD \citep{evci2022gradmax}. Splitting steepest descent uses the
eigenstructure of a splitting matrix to select neurons and symmetric
splitting directions \citep{liu2019splitting}. Firefly optimizes candidate
expansions within a bounded functional neighborhood and selects additions
using Taylor-based contribution scores under a growth budget
\citep{wu2020firefly}. Our zero-point probes share this use of derivatives
to assess function-preserving extensions. Unlike neuron-splitting methods, we
grow complete angular--temporal bands in each Gaussian's fixed appearance
basis, whose gradients incorporate both the candidate basis and its
contribution through alpha compositing (Eq.~\eqref{eq:blendweight}).

Gradient agreement across observations also connects to generalization.
AND-mask filters coordinate updates by gradient-sign agreement across
environments \citep{parascandolo2021andmask}. GSNR relates generalization
to the ratio of a parameter's squared mean gradient to its gradient
variance \citep{liu2020gsnr}. Coherent Gradients decomposes the squared norm
of a summed gradient into self terms and cross-example
inner products \citep{chatterjee2020coherent}. We use the distinct-pair
terms of this same decomposition for each inactive candidate band,
normalized by gradient energy and visibility count
(Eq.~\eqref{eq:agreement-normalization}), to select bands and scale
bounded updates. Joint rendering then tests the resulting finite proposal
before activation.
\FloatBarrier

\Needspace{8\baselineskip}
\section{Training Algorithm and Method Derivations}
\label{app:method}

\subsection{Training Algorithm}
\label{app:algorithm}

Algorithm~\ref{alg:occamsplat} summarizes the training loop using the band
sequence in Eq.~\eqref{eq:chain} and the allocation settings in
Appendix~\ref{app:impl}. Among bands with eligible candidates
($\mathcal P_k\neq\varnothing$), each event tests the band with the fewest
prior evaluations $h_k$ (ties broken toward higher band index).

\begin{algorithm}[!ht]
\caption{\methodname{} training with verified appearance growth}
\label{alg:occamsplat}
\small
\begin{algorithmic}[1]
\Require Training observations, initial model $\theta_0$, allocation schedule, radius $r$, relative threshold $\tau_{\mathrm{rel}}$
\State Initialize DC-only $\theta\gets\theta_0$, levels $\ell_i\gets0$, and band-test counts $h_j\gets0$
\For{each training iteration}
    \State Update $\theta$ by backbone training, including scheduled topology changes
    \If{an allocation event is due}
        \State Sample pairwise-disjoint training sets $\mathcal W$, $\mathcal R$, and $\mathcal V$
        \State Probe next-band gradients at $0$ on $\mathcal W$, holding $\theta$ fixed (Eq.~\eqref{eq:score})
        \State Compute $\bar{\mathbf g}_i,\rho_i$ (Eq.~\eqref{eq:coherence}); set $\rho_i\gets0$ if $m_i<2$ or statistics are invalid
        \State $\mathcal P_j\gets\{i:\ell_i=j-1,\ \rho_i>0\}$ for $j=1,\ldots,5$
        \State \textbf{if} all $\mathcal P_j=\varnothing$ \textbf{then continue}
        \State $j\gets\arg\min_{k:\mathcal P_k\ne\varnothing}h_k$; $\mathcal P\gets\mathcal P_j$; $h_j\gets h_j+1$
        \State $\Delta\boldsymbol\beta_i^+\gets-r\sqrt{\rho_i}\,\bar{\mathbf g}_i/\|\bar{\mathbf g}_i\|_F$ for $i\in\mathcal P$
        \State $\theta_{\mathcal P}\gets\theta$; append band $j$ to $\theta_{\mathcal P}$ with coefficients $\Delta\boldsymbol\beta_i^+$ for $i\in\mathcal P$
        \State $\Delta\mathcal L_{\mathcal R}\gets\mathcal L_{\mathcal R}(\theta_{\mathcal P})-\mathcal L_{\mathcal R}(\theta)$
        \If{$\Delta\mathcal L_{\mathcal R}<-\tau_{\mathrm{rel}}\mathcal L_{\mathcal R}(\theta)$}
            \State $\Delta\mathcal L_{\mathcal V}\gets\mathcal L_{\mathcal V}(\theta_{\mathcal P})-\mathcal L_{\mathcal V}(\theta)$
            \If{$\Delta\mathcal L_{\mathcal V}<-\tau_{\mathrm{rel}}\mathcal L_{\mathcal V}(\theta)$}
                \State $\theta\gets\theta_{\mathcal P}$; $\ell_i\gets\ell_i+1$ for $i\in\mathcal P$
            \EndIf
        \EndIf
    \EndIf
\EndFor
\State \Return $\theta$, $\{\ell_i\}$
\end{algorithmic}
\end{algorithm}

\subsection{Agreement Normalization and Local Descent}
\label{app:coherence}
\label{app:proposal}

For a candidate extension of Gaussian $G_i$ in Eq.~\eqref{eq:score} with
$\theta$ fixed and $n=|\mathcal W|$, write $\mathcal L_{s'}(B)$ for
$\mathcal L_{s'}(\theta;B)$. When $\mathcal L_{s'}$ is differentiable at
$B=0$, a small step along observation $s$'s negative probe gradient changes
observation $s'$'s loss by
\begin{equation*}
\mathcal L_{s'}(-\eta\mathbf g_i^{(s)})-\mathcal L_{s'}(0)
=-\eta\big\langle\mathbf g_i^{(s')},\mathbf g_i^{(s)}\big\rangle_F
+o(\eta),\qquad \eta\to0^+,
\end{equation*}
so a positive pairwise inner product indicates first-order cross-view
compatibility. Let $U_i=\frac{2}{n(n-1)}\sum_{s<s'}\langle\mathbf g_i^{(s)},\mathbf g_i^{(s')}\rangle_F$,
$S_i=\sum_{s\in\mathcal W}\mathbf g_i^{(s)}$, and
$E_i=\sum_{s\in\mathcal W}\|\mathbf g_i^{(s)}\|_F^2$.
Observations where $G_i$ is unseen contribute zero gradients, leaving at
most $m_i$ nonzero terms. Since $n(n-1)U_i=\|S_i\|_F^2-E_i$ and
Cauchy--Schwarz gives $0\leq\|S_i\|_F^2\leq m_i E_i$, normalizing by
$(m_i-1)E_i$ for $m_i\geq 2$ and $E_i>0$ yields Eq.~\eqref{eq:coherence}
and its uniform range:
\begin{equation}
\rho_i=\frac{n(n-1)U_i}{(m_i-1)E_i}
=\frac{\|S_i\|_F^2-E_i}{(m_i-1)E_i}\in[-1,1].
\label{eq:agreement-normalization}
\end{equation}
Hence $\rho_i$ shares the sign of $U_i$ and is invariant to positive
gradient rescaling. Moreover, $\rho_i>0$ implies $\|S_i\|_F^2>E_i>0$, so
$\bar{\mathbf g}_i=S_i/n\neq 0$ and the normalized update
$\Delta\boldsymbol\beta_i^+=-r\sqrt{\rho_i}\,\bar{\mathbf g}_i/\|\bar{\mathbf g}_i\|_F$
in Eq.~\eqref{eq:virtualupdate} is well-defined; for any nonempty
$\mathcal P$, the directional derivative of the mean probe loss $F$ on
$\mathcal W$ along the joint update $\Delta$ is
$-r\sum_{i\in\mathcal P}\sqrt{\rho_i}\,\|\bar{\mathbf g}_i\|_F<0$, defining
a strict local descent direction on $\mathcal W$.

\subsection{Cross-Gaussian Coupling Under Finite Updates}
\label{app:verification}

At finite step sizes, concurrent candidate updates interact through alpha
compositing and the image loss. Vectorizing $\Delta\boldsymbol\beta_i^+$ as
$\boldsymbol\delta_i$ and collecting $\boldsymbol\delta=(\boldsymbol\delta_i)_{i\in\mathcal P}$,
a second-order expansion of the mean probe loss $F$ around $0$ (away from
$\mathrm L_1$ residual kinks and color clamping) gives
\begin{equation*}
F(\boldsymbol\delta)-F(0)
=\sum_{i\in\mathcal P}\langle\bar{\mathbf g}_i,\Delta\boldsymbol\beta_i^+\rangle_F
+\frac12\sum_{i,j\in\mathcal P}\boldsymbol\delta_i^\top H_{ij}\boldsymbol\delta_j
+o(\|\boldsymbol\delta\|_2^2).
\end{equation*}
Because fixed-geometry alpha compositing is affine in the candidate SH
coefficients, the rendered image has zero second derivative with respect to
$\boldsymbol\delta$; with block image Jacobian $J_i^{(s)}$ and image-loss
Hessian $H_{\mathrm{img}}^{(s)}$, the chain rule yields
\begin{equation*}
H_{ij}=\frac1n\sum_{s\in\mathcal W}
\bigl(J_i^{(s)}\bigr)^\top H_{\mathrm{img}}^{(s)}J_j^{(s)}.
\end{equation*}
Overlapping pixel projections and spatial windows in SSIM make $H_{ij}\neq 0$
for $i\neq j$. Per-Gaussian agreement scores do not observe these off-diagonal
couplings, motivating the finite-step joint rendering checks on $\mathcal R$
and $\mathcal V$ (Sec.~\ref{sec:audit}).

\subsection{Pivoted Householder 4D Slicing}
\label{app:householder-slice}

Partition $G_i$'s 4D rotation--scale factor $\mathbf M_i\in\R^{4\times 4}$ (Sec.~\ref{sec:prelim}) into spatial rows $\mathbf M_{x,i}\in\R^{3\times 4}$ and temporal row $\mathbf m_{t,i}^\top\in\R^{1\times 4}$, so $\sigma_{t,i}=\|\mathbf m_{t,i}\|_2$ and the unit temporal direction is $\mathbf u_i=\mathbf m_{t,i}/\sigma_{t,i}$.
Selecting the dominant coordinate $p=\arg\max_{q\in\{1,\ldots,4\}}|u_{i,q}|$, the Householder reflection $\mathbf H_i=\mathbf I_4-2\mathbf w_i\mathbf w_i^\top/\|\mathbf w_i\|_2^2$ with $\mathbf w_i=\mathbf u_i+\operatorname{sign}(u_{i,p})\mathbf e_p$ maps $\mathbf u_i$ to $-\operatorname{sign}(u_{i,p})\mathbf e_p$ without sign cancellation.
Removing column $p$ of $\mathbf H_i$ leaves three orthonormal columns $\mathbf Q_{3,i}\in\R^{4\times 3}$ satisfying $\mathbf Q_{3,i}^\top\mathbf u_i=\mathbf 0$ and $\mathbf Q_{3,i}\mathbf Q_{3,i}^\top=\mathbf I_4-\mathbf u_i\mathbf u_i^\top$, so $[\,\mathbf Q_{3,i}\;\;\mathbf u_i\,]$ is orthogonal and $\mathbf m_{t,i}^\top[\,\mathbf Q_{3,i}\;\;\mathbf u_i\,]=[\,\mathbf 0^\top\;\;\sigma_{t,i}\,]$.
Setting $\mathbf F_i=\mathbf M_{x,i}\mathbf Q_{3,i}$ and $\mathbf v_i=\mathbf M_{x,i}\mathbf u_i$ gives the block factorization in Eq.~\eqref{eq:householder-slice}, under which $\boldsymbol\sigma_{xt,i}=\mathbf M_{x,i}\mathbf m_{t,i}=\sigma_{t,i}\mathbf v_i$ and
\begin{equation*}
\boldsymbol\Sigma_{3\mathrm{D},i}
=\boldsymbol\Sigma_{xx,i}-\frac{1}{\sigma_{t,i}^2}\boldsymbol\sigma_{xt,i}\boldsymbol\sigma_{xt,i}^\top
=\mathbf M_{x,i}(\mathbf I_4-\mathbf u_i\mathbf u_i^\top)\mathbf M_{x,i}^\top
=\mathbf F_i\mathbf F_i^\top,
\end{equation*}
recovering the conditional 3D Gaussian of Eq.~\eqref{eq:prelim-slice} at $t=t_s$ without outer-product subtraction.
\FloatBarrier

\section{Extended Experiments}
\label{sec:extended}

\subsection{Implementation and Evaluation Details}
\label{app:impl}

Training and allocation settings follow Sec.~\ref{sec:impl}.

\textbf{Uniform 4DSH baseline.}
Uniform 4DSH allocates the full coefficient tensor and follows a
3DGS-style progressive angular SH-degree schedule~\citep{kerbl2023gaussians}.
The angular degree starts at $0$ and increases globally by one every 1k
iterations until reaching $3$. The temporal degree then increases at the
same interval up to $2$. All Gaussians share these active degrees.

\textbf{Training recipe on N3DV.}
Both 7k N3DV configurations sample 4 training views per iteration and scale
the FastGS schedule to this length: densification runs every 100 iterations
between 500 and 3500, final FastGS prunes at iterations 4200, 4900, 5600, and
6300 remove Gaussians with opacity below $0.1$ or a normalized multi-view error
score above $0.9$, and the position learning rate decays over the 7k
iterations. Uniform 4DSH retains the remaining settings of our 4DGS
implementation: it resets opacity at iteration 3000 and thereafter removes
Gaussians whose largest scale exceeds $0.1$ of the camera extent during
densification, enforces a cap of 1.6M Gaussians that is not reached within 7k
iterations, initializes temporal standard deviation to $0.14$ of the clip
duration, and updates temporal centers by roughly $0.12$ frame per optimizer
step on our $[0,1]$ time axis, compared with roughly $0.012$ in the official
4DGS code. \methodname{} instead multiplies the opacity of Gaussians drawn in
each iteration by $0.998$ from iteration 500 to 3500 without opacity resets or
that scale prune, imposes no primitive cap, initializes temporal standard
deviation to $0.035$ of the clip duration, and moves temporal centers by
$0.012$ frame per step.

\methodname{} adds two training safeguards and runs 34 allocation events at
iterations 570, 650, \ldots, 3210. First, let $S$ denote the $0.1\%$ quantile
of initial point distances to the nearest training camera. Every 100
iterations after iteration 500, \methodname{} removes Gaussians whose drawn
time window contains no frame timestamp, as well as Gaussians whose center
over that window comes within $0.5S$ of a training camera, or travels more
than $1.5S$ while coming within $1.25S$ of one. Second, each training camera
$c$ has a learned zero-mean RGB log-gain $\mathbf g_c\in\mathbb R^3$ with
learning rate decaying from $10^{-3}$ to $10^{-4}$ that scales its rendered
image before the loss via $\mathbf I_c'=\mathbf I_c\odot\exp(\mathbf g_c)$;
the held-out camera is rendered without a gain.

\textbf{Longer N3DV schedules.}
The 30k Uniform 4DSH baseline uses the original 30k schedule, with
densification scheduled until 15k and final prunes at 18k, 21k, 24k, and 27k,
without opacity resets and with the same 1.6M cap; it reaches this cap by
iteration 10k on every scene and neither densifies nor prunes from then until
the first final prune. The ablations and diagnostics in
Sec.~\ref{sec:mechanism-exp} and
Appendices~\ref{app:component-ablations}--\ref{app:allocation-diagnostics} use a
15k-iteration schedule with 81 allocation events up to iteration 7000, under
which \methodname{} activates $12.8\%$ of non-DC rows on N3DV.

\textbf{Topology and band order.}
Densification uses gradient thresholds, with splits sampled jointly in
$(\mathbf{x},t)$. In \methodname{}, clone and split children inherit the
parent's active prefix.
Topology changes reset probe statistics but preserve band-test counts.
The band sequence in Eq.~\eqref{eq:chain} follows the native 4DSH layout,
which stores all angular rows of one temporal frequency before those of
the next.

\textbf{Allocator implementation.}
For each Gaussian, we zero its probe gradient in observations where its
projected radius is nonpositive. The count $m_i$ includes observations
with positive projected radius, while the mean gradient is averaged over
the full window $\mathcal W$, including zeroed gradients.
Eligibility requires $m_i\geq2$, finite $U_i>0$, finite
$\rho_i\geq0$, and a finite, nonzero mean-gradient norm.
Under the normalization in Eq.~\eqref{eq:agreement-normalization},
$U_i>0$ is equivalent to positive $\rho_i$, as required by
Algorithm~\ref{alg:occamsplat}.
We accumulate distinct-pair inner products directly, without subtracting
squared norms. Among bands with eligible candidates, we select the one
with the fewest previous tests, breaking ties in favor of the larger index.

\textbf{Verification and threshold.}
For each observation in a verification set, we render the current model
$\theta$ and the fixed joint proposal $\theta_{\mathcal P}$ once each.
Thus, each verification uses two render calls per observation, independent
of the number of candidate Gaussians. We evaluate $\mathcal V$ only after
the proposal passes the check on $\mathcal R$.
Both checks use $\tau_{\mathrm{rel}}=10^{-4}$.

\textbf{Rasterizer and CPS implementation.}
We implement the prefix evaluation and factorized 4D slicing of
Sec.~\ref{sec:rasterizer} in a custom CUDA rasterizer built on the
tile-sorting and \texttt{FP16} alpha-blending pipeline of
InstantGS~\citep{kim2026instantgs}. One kernel launch renders up to four
training views with distinct cameras and timestamps while keeping camera
matrices on the GPU, skips primitives whose marginal temporal weight does not
exceed $0.05$ in any view of the batch, shares $(\mathbf F_i,\mathbf v_i)$
from Eq.~\eqref{eq:householder-slice} across active views, and stores
projected 2D conics as \texttt{FP16} Cholesky factors. During training, the
packed non-DC buffer $\mathbf B_{\mathrm{act}}$ is passed directly to Adam so
gradient accumulation and optimizer state cover only the $\sum_i K_i$ active
rows, repacking only when topology or band levels change. At test time, we
pack the converged model into CPS once, detach static parameters from
\texttt{autograd}, and run a \texttt{forward-only} pass that omits backward
buffers and host visibility readbacks.

\textbf{Evaluation protocol.}
All experiments and standardized baseline evaluations ($^{*}$) run on a single
RTX~4090 at each benchmark's evaluation resolution. On N3DV, evaluation uses all
300 held-out \texttt{cam00} frames at $1352\times1014$: the 7k rows and 15k
ablations report scene means over three random seeds at the final checkpoint
($0.08$\,dB PSNR std.\ on the 7k runs), with FPS and qualitative renders taken
from the first seed, whereas Uniform 4DSH (30k) uses one run per scene at its
best in-training test evaluation (mean of per-channel PSNRs). MeetRoom,
Technicolor, and VRU Basketball use final checkpoints from one run per scene
(dataset protocols in Appendices~\ref{app:meetroom}--\ref{app:vru}).
DSSIM$_1$ and DSSIM$_2$ denote $(1-\mathrm{SSIM})/2$, with SSIM computed
using \texttt{scikit-image} on RGB images normalized to $[0,1]$ and
\texttt{data\_range} set to $1$ and $2$, respectively; model sizes for
\methodname{} and Uniform 4DSH refer to uncompressed storage.

\subsection{Component Ablations}
\label{app:component-ablations}

We ablate verification, agreement-based step scaling, and positive-agreement
filtering on N3DV under a matched 15k budget to measure their effects on
reconstruction quality, active capacity, and training time
(Table~\ref{tab:component-ablations}). Within each repeat, A0--A4 share
initialization, optimizer, learning-rate schedules, densification rules,
observation streams, and random seeds. Geometry and topology remain trainable,
and results use the final checkpoints. Metrics are averaged over frames,
repeated runs, and then scenes.

\begin{table}[!htbp]
\centering
\caption{\textbf{Component ablations on N3DV.}
\cmark/\xmark: on/off.
$\mathcal R/\mathcal V$: proposal check/audit;
$\rho>0$: agreement filter; $\sqrt{\rho}$: step scaling
($r\sqrt{\rho_i}$ vs.\ $r$).
Rows: active non-DC share; Train: relative to A0 (15k schedule).}
\label{tab:component-ablations}
\small
\setlength{\tabcolsep}{2.4pt}
\renewcommand{\arraystretch}{1.0}
\begin{tabular*}{\linewidth}{@{\extracolsep{\fill}}lccccrrr@{}}
\toprule
Variant & $\mathcal R$ & $\mathcal V$ & $\rho{>}0$ & $\sqrt{\rho}$ & PSNR$\uparrow$ & Rows (\%)$\downarrow$ & Train ($\times$)$\downarrow$ \\
\midrule
A0 (Full) & \cmark & \cmark & \cmark & \cmark & {32.28} & {12.8} & {1.00} \\
A1 ($\mathcal R$ only) & \cmark & \xmark & \cmark & \cmark & {31.93} & {25.0} & {1.47} \\
A2 (Direct activation) & \xmark & \xmark & \cmark & \cmark & {31.75} & {58.6} & {3.71} \\
A3 (Fixed radius) & \cmark & \cmark & \cmark & \xmark & {31.26} & {7.3} & {0.91} \\
A4 (No $\rho$ filter) & \cmark & \cmark & \xmark & \xmark & {29.30} & {11.4} & {0.95} \\
\bottomrule
\end{tabular*}
\end{table}

\textbf{Ablating verification.}
Removing the audit on $\mathcal V$ (Full to A1) lowers PSNR by
$0.35$\,dB and raises the active non-DC-row share from $12.8\%$ to $25.0\%$.
Removing the remaining check on $\mathcal R$ (A1 to A2) costs another
$0.18$\,dB and increases this share to $58.6\%$.
Under the same 15k-iteration budget, A1 and A2 take $1.47\times$ and
$3.71\times$ the training time of Full, respectively.
Gating capacity growth on joint rendering gains across disjoint training
observations yields higher final quality
with a smaller active-row share and shorter total training time.

\textbf{Ablating step scaling and agreement filtering.}
Replacing the agreement-scaled step $r\sqrt{\rho_i}$ with a fixed radius
$r$ (Full to A3) lowers PSNR by $1.02$\,dB and the active-row share to
$7.3\%$. Because verification tests the proposed coefficients, step
scaling also affects band activation. Further removing the
positive-agreement filter (A3 to A4) costs another $1.96$\,dB and raises
the row share to $11.4\%$, worsening both quality and allocation efficiency.

\textbf{Proposal validity.}
A0--A2 share probing, positive-agreement selection, bounded updates, and
band selection, but A2 applies every nonempty, numerically valid proposal.
A4 removes the agreement filter but keeps the other eligibility conditions: the next inactive band is tested on a Gaussian with at least 2 visible probe observations, finite statistics, and nonzero mean gradients.

\textbf{Alternative admission rules.}
Table~\ref{tab:verification-controls} extends
Table~\ref{tab:component-ablations} with a pooled four-observation check under
the same protocol. Evaluating a single check over all four observations rather
than splitting them sequentially across $\mathcal R$ and $\mathcal V$ lowers
PSNR by $0.20$\,dB and activates $22.8\%$ of non-DC rows.

\begin{table}[!htbp]
\centering
\caption{\textbf{Verification controls on N3DV.}
Means over the 6 scenes, extending Table~\ref{tab:component-ablations}.
``Observations'' is the number of check observations per decision.}
\label{tab:verification-controls}
\footnotesize
\setlength{\tabcolsep}{5.0pt}
\renewcommand{\arraystretch}{1.04}
\begin{tabular*}{\linewidth}{@{\extracolsep{\fill}}lrrr@{}}
\toprule
Variant & PSNR$\uparrow$ & Active rows (\%) & Observations \\
\midrule
Full (checks on $\mathcal R$, then $\mathcal V$) & 32.28 & 12.8 & 2 + 2 \\
One check on 4 pooled observations & 32.08 & 22.8 & 4 \\
$\mathcal R$ only (A1) & 31.93 & 25.0 & 2 \\
Direct activation (A2) & 31.75 & 58.6 & 0 \\
\bottomrule
\end{tabular*}
\end{table}

\subsection{Adaptive-SH Implementation and Budget Matching}
\label{app:adaptive-sh-ablation}

The comparison in Table~\ref{tab:adaptive-sh-protocol} evaluates three
appearance allocators on N3DV, sharing the 4DGS
backbone, initialization, training observations, optimizer, densification
configuration, and full 4DSH basis. The EfficientGS-style rule grows bands by
compositing-weighted residual ranking~\citep{liu2024efficientgs}, whereas the
learned-mask rule optimizes independent band masks under a row-weighted
sparsity penalty~\citep{wang2024rdo,lee2025temporal}. Both rules operate over
the five band groups in Eq.~\eqref{eq:chain}; they adapt only the
appearance-allocation rule within the shared backbone rather than reproducing
the full source systems.

For each run, a 15k-iteration \methodname{} reference sets both
the elapsed-time budget and the target count $B^\star$ of active non-DC RGB
rows. All timed runs, including a fresh reference run, share an elapsed-time
learning-rate schedule and renderer, with scoring, warm-up, and verification
included in the measured time. Using training data only, we tune each
baseline's growth fraction or sparsity penalty to satisfy
$|B-B^\star|\leq\max(16,0.01B^\star)$, without accessing our agreement scores
or verification decisions. Per-run row counts, Gaussian counts, and matching
errors are retained, and any unmatched runs are flagged separately.

\subsection{Allocation and Band Diagnostics}
\label{app:allocation-diagnostics}

We also ran the visibility-intervention and band-prefix analyses on
additional datasets; Fig.~\ref{fig:motivation} and
Table~\ref{tab:structure}(b) report the N3DV results, and the paragraphs below
detail each diagnostic protocol.

\begin{table}[!htbp]
\centering
\caption{\textbf{Learned allocation and reconstruction contribution.}
(a) Active appearance capacity across Gaussian motion groups on the
6 N3DV scenes. Groups are defined after training using Gaussian center
displacement. (b) DC-only interventions in Uniform 4DSH. Results are averaged
over repeated runs and scenes.
``Active rows'' is the share of the 47 non-DC rows that are active.
(c) Outcomes of the 486 allocation events of the six N3DV runs:
share of proposals that pass the check on $\mathcal R$, the audit on
$\mathcal V$ given $\mathcal R$, and both.}
\label{tab:structure}
\footnotesize
\setlength{\tabcolsep}{5.0pt}
\renewcommand{\arraystretch}{1.04}
\textit{(a) Appearance capacity by Gaussian motion}\\[2pt]
\begin{tabular*}{\linewidth}{@{\extracolsep{\fill}}lrr@{}}
\toprule
Motion group & Population & Active rows$\downarrow$ \\
\midrule
Low-motion ($\leq2$ median scales) & 40.2\% & 12.8\% \\
Motion-associated & 59.8\% & 12.9\% \\
Displacement: lower $90\%$ & 90.0\% & 12.2\% \\
Displacement: top $10\%$ & 10.0\% & 17.7\% \\
\bottomrule
\end{tabular*}

\vspace{5pt}
\textit{(b) DC-only intervention in a Uniform 4DSH model}\\[2pt]
\begin{tabular*}{\linewidth}{@{\extracolsep{\fill}}lrrr@{}}
\toprule
Modified subset (by blending weight) & Subset size & PSNR drop (dB)$\downarrow$ & LPIPS increase$\downarrow$ \\
\midrule
Least seen & 30\% & 0.01 & 0.0001 \\
Random, matched size & 30\% & 1.14 & 0.0060 \\
Most seen & 30\% & 3.95 & 0.0259 \\
\bottomrule
\end{tabular*}

\vspace{5pt}
\textit{(c) Outcomes of allocation events by band}\\[2pt]
\begin{tabular*}{\linewidth}{@{\extracolsep{\fill}}lrrrrrr@{}}
\toprule
Outcome & $A_1$ & $A_2$ & $A_3$ & $T_1$ & $T_2$ & All \\
\midrule
Pass $\mathcal R$ (\%) & 58.3 & 62.5 & 70.8 & 38.5 & 32.4 & 52.3 \\
Pass $\mathcal V$, given $\mathcal R$ (\%) & 53.6 & 63.3 & 61.8 & 18.9 & 27.3 & 49.6 \\
Accepted (\%) & 31.2 & 39.6 & 43.8 & 7.3 & 8.8 & 25.9 \\
\bottomrule
\end{tabular*}
\end{table}

\textbf{Allocation controls.}
For the controls in Sec.~\ref{sec:mechanism-exp}, visibility ranking assigns
capacity levels in descending order of cumulative blending weight over
training observations. We reset the appearance optimizer states and refit
both DC and active non-DC coefficients using identical observations and
learning rates. Random-reassignment results are averaged over 3
permutations per model, then over repeated runs and scenes. Uniform $A_1$ and $A_2$ use the same refit
protocol, with non-DC-row shares $3/47$ and $8/47$.

\textbf{Motion and visibility diagnostics.}
After training, we group Gaussians by the displacement of their
conditional centers (Table~\ref{tab:structure}(a)).
A Gaussian is motion-associated when its conditional center moves more than 2 median Gaussian scales over its temporal support $(\mu_t\pm2\sigma_t)$, clipped to the sequence. The last two rows split Gaussians at the 90th percentile of this displacement.
For the DC-only interventions in Table~\ref{tab:structure}(b), we measure visibility in Uniform 4DSH models trained on the 6 N3DV scenes as accumulated blending weight
$\sum_{s,p}w_{i,p}^{(s)}$ over 600 training view--time observations spanning
all training cameras and the full sequence. Quality changes are evaluated
over all 300 frames of the held-out camera and averaged over repeated runs and scenes.

For Fig.~\ref{fig:occlusion}, we instead use the retained models, accumulating blending
weights over $24$--$25$ training view--time observations.  Gaussians are
grouped into visibility deciles, and each curve reports the mean active
share of the 47 non-DC coefficient rows in each decile, averaged over repeated runs.

\Needspace{5\baselineskip}
\textbf{Evaluation of band prefixes.}
The cumulative-prefix experiment in Fig.~\ref{fig:motivation} zeroes coefficients above each tested prefix in Uniform 4DSH models trained on the 6 N3DV scenes; gains are averaged over repeated runs and scenes.
Dynamic regions comprise the $10\%$ of pixels whose ground
truth varies most over the 300 frames of the fixed test camera; the
remaining pixels form the static regions.

\textbf{Band granularity and activation order.}
Our fixed order (Eq.~\eqref{eq:chain}) activates temporal bands $T_1,T_2$
only after all angular bands $A_1$--$A_3$. We test two variants on N3DV (15k schedule) that split
each temporal band into four angular blocks ($l=0,\ldots,3$):
\emph{$A\!\to\!T$ (full bands)} follows the original sequence;
\emph{$A\!\to\!T$ (split $T$)} allows $A_1$--$A_3$ in any order, testing
temporal blocks only after all three angular bands are active; and \emph{Free $A/T$ (split $T$)}
tests any inactive band or block, including temporal blocks before full
angular expansion. Both alternatives increase training time
without a clear PSNR gain (Table~\ref{tab:band-order}), and free activation
raises the temporal-to-angular row ratio without improving reconstruction quality.
We therefore retain full bands and angular-first order so each Gaussian's capacity is represented by a single contiguous prefix length.

\begin{table}[!htbp]
\centering
\caption{\textbf{Band-order and granularity ablation on N3DV.} $T/S$ denotes the scene-mean ratio of active RGB rows with $k>0$ to those with $k=0,l>0$ (DC excluded); Train is relative to full bands.}
\label{tab:band-order}
\footnotesize
\setlength{\tabcolsep}{6pt}
\renewcommand{\arraystretch}{1.06}
\begin{tabular*}{0.72\linewidth}{@{\extracolsep{\fill}}lrrr@{}}
\toprule
Variant & PSNR$\uparrow$ & $T/S$ & Train$\downarrow$ \\
\midrule
$A\!\to\!T$ (full bands) & 32.28 & 0.25 & 1.00 \\
$A\!\to\!T$ (split $T$) & 32.30 & 0.21 & 1.06 \\
Free $A/T$ (split $T$) & 32.14 & 0.79 & 1.18 \\
\bottomrule
\end{tabular*}
\end{table}

\textbf{Verification and agreement diagnostics.}
Table~\ref{tab:structure}(c) summarizes the 486 allocation events across the
six N3DV runs. Overall, $52.3\%$ of proposals pass the check on $\mathcal R$
and $49.6\%$ of those also pass the audit on $\mathcal V$, yielding a $25.9\%$
acceptance rate, with temporal bands filtered more strictly than angular bands
at both stages. To test how gradient agreement relates to out-of-event
rendering gain, we sort each proposal's candidate Gaussians by agreement
$\rho_i$ into four equal quartiles and evaluate each quartile's joint update on
8 training observations outside $\mathcal W$, $\mathcal R$, and $\mathcal V$.
Among accepted proposals, this held-out training loss drops by $0.016\%$,
$0.036\%$, $0.060\%$, and $0.084\%$ from the lowest to the highest quartile,
compared with $0.052$--$0.055\%$ for random $25\%$ candidate subsets. For
proposals rejected at $\mathcal R$, even the highest-agreement quartile
increases this loss by $0.030\%$. Evaluated as whole proposals, accepted
updates reduce the held-out training loss by $0.14\%$ on average, whereas
proposals rejected at $\mathcal R$ would have increased it by $0.06\%$.
\FloatBarrier

\subsection{MeetRoom Benchmark}
\label{app:meetroom}

\begin{table}[!htbp]
\centering
\caption{\textbf{Quantitative results on MeetRoom} \citep{li2022streamrf}.
Sizes (MB) and training times cover the 300-frame sequence, with published per-frame values multiplied by 300 ($^{c}$: compressed).
$^{*}$Standardized evaluation under identical data preparation: 3DGStream DSSIM and LPIPS use frames 1--299, QUEEN-s FPS decodes streams before timing, and ${\sim}$ marks training times extrapolated from frames 0--30.
$^{1}$Raw-footage preparation, indicative only. $^{2}$Mean over four scenes, including ``Stepin''.
$^{\dagger}$Gaussians per frame.}
\label{tab:meetroom}
\footnotesize
\setlength{\tabcolsep}{2.1pt}
\renewcommand{\arraystretch}{1.08}
\begin{tabular*}{\linewidth}{@{\extracolsep{\fill}}lllllrrrrl@{}}
\toprule
& \multicolumn{4}{c}{Reconstruction quality}
& \multicolumn{4}{c}{Efficiency} & \\
\cmidrule(lr){2-5}\cmidrule(lr){6-9}
Method & PSNR$\uparrow$ & DSSIM$_1\downarrow$ & DSSIM$_2\downarrow$ &
LPIPS$\downarrow$ & FPS$\uparrow$ & Size & \#GS$\downarrow$ & Train$\downarrow$ & Hardware \\
\midrule
\multicolumn{10}{@{}l@{}}{\textit{Reported in the original papers}} \\
3DGStream & 30.79 & -- & -- & -- & 288 & 1230 & -- & 30\,m & RTX 3090 \\
QUEEN-s$^2$ & 31.14 & -- & -- & -- & 421 & $135^{c}$ & -- & 19\,m & A100 \\
ComGS-s$^2$ & 31.49 & -- & -- & -- & 98 & $8.4^{c}$ & -- & 2.4\,h & A100 \\
Swift4D & \rankcell{2}{32.05} & -- & -- & -- & -- & 40 & -- & 18\,m & RTX 3090 \\
IGS-l$^1$ & 30.13 & -- & -- & -- & 252 & 378 & -- & 16\,m & -- \\
Scale-GS$^1$ & \rankcell{3}{31.58} & -- & -- & -- & 276 & -- & -- & \rankcell{3}{15\,m} & RTX 4090 \\
StreamSTGS$^1$ & 27.41 & -- & -- & -- & 126 & $43^{c}$ & -- & 2.4\,h & RTX A6000 \\
DLGStream$^1$ & 27.48 & -- & -- & -- & 166 & $23^{c}$ & -- & 35\,m & -- \\
\midrule
\multicolumn{10}{@{}l@{}}{\textit{Standardized evaluation (identical data preparation)}} \\
3DGStream$^{*}$ & 30.50 & 0.033 & 0.016 & 0.050 & 278 & 1261 & 0.19M$^{\dagger}$ & ${\sim}34$\,m & RTX 4090 \\
QUEEN-s$^{*}$ & 30.65 & \rankcell{3}{0.028} & \rankcell{2}{0.013} & 0.049 & \rankcell{3}{526} & $181^{c}$ & 0.23M$^{\dagger}$ & ${\sim}23$\,m & RTX 4090 \\
Swift4D$^{*}$ & 31.09 & \rankcell{3}{0.028} & \rankcell{3}{0.014} & \rankcell{2}{0.043} & 128 & 55 & 0.17M & 17\,m & RTX 4090 \\
\midrule
Uniform 4DSH (7k) & 31.55 & \rankcell{2}{0.027} & \rankcell{2}{0.013} & \rankcell{3}{0.044} & \rankcell{2}{557} & 252 & 0.39M & \rankcell{2}{4.1\,m} & RTX 4090 \\
\textbf{\methodname{}} (7k) & \rankcell{1}{32.32} & \rankcell{1}{0.026} & \rankcell{1}{0.012} & \rankcell{1}{0.042} & \rankcell{1}{4786} & 46 & 0.46M & \rankcell{1}{0.9\,m} & RTX 4090 \\
\bottomrule
\end{tabular*}
\end{table}

\textbf{Setup and training recipe.}
MeetRoom \citep{li2022streamrf} comprises 3 sequences of 300 frames at $1280{\times}720$, captured with 13 Azure Kinect cameras. Following \citet{sun2024threedgstream}, we undistort all views to a common pinhole model using first-frame COLMAP calibrations, hold out \texttt{cam00}, and average metrics across its 300 frames and the 3 scenes. \methodname{} and Uniform 4DSH train for 7k iterations on the remaining 12 cameras with camera extent $2.5$ and their N3DV recipes of Appendix~\ref{app:impl}: \methodname{} runs 34 allocation events from iteration 570 to 3210 under the settings of Sec.~\ref{sec:impl} and accepts proposals by Eq.~\eqref{eq:promotion}, while Uniform 4DSH resets opacity once at iteration 3000 without reaching its 1.6M cap.

\textbf{Standardized comparison.}
Prior MeetRoom studies, namely 3DGStream \citep{sun2024threedgstream}, QUEEN \citep{girish2024queen}, ComGS \citep{chen2025comgs}, Swift4D \citep{wu2025swift4d}, IGS \mbox{\citep{yan2025igs}}, Scale-GS \citep{yang2025scalegs}, StreamSTGS \citep{ke2025streamstgs}, and DLGStream \citep{ke2026dlgstream}, report figures across differing data protocols and hardware platforms (Table~\ref{tab:meetroom}, upper rows). For a controlled comparison, the lower block evaluates official codebases on the same GPU under identical data preparation. In this standardized setup, \methodname{} attains the highest PSNR at $32.32$\,dB, the highest frame rate at $4786$\,FPS, and the smallest model at $46$\,MB, training in $0.9$\,min. Swift4D's paper-reported $32.05$\,dB reflects custom COLMAP calibrations and preprocessing noted in Swift4D issues \#15 and \#16; under standardized data preparation, its official codebase reaches $31.09$\,dB.

On the individual scenes ``discussion'', ``trimming'', and ``vrheadset'', \methodname{} achieves $32.07$, $32.76$, and $32.13$\,dB, respectively, compared with $30.69$, $32.40$, and $31.57$\,dB for Uniform 4DSH. Mean DSSIM$_1$, DSSIM$_2$, and LPIPS are $0.026$, $0.012$, and $0.042$ for \methodname{} versus $0.027$, $0.013$, and $0.044$ for Uniform 4DSH, with $2.7$--$5.1\%$ of non-DC rows active ($3.8\%$ mean).
\par
\FloatBarrier

\Needspace{8\baselineskip}
\subsection{Technicolor Light-Field Benchmark}
\label{app:technicolor}

\textbf{Setup and training recipe.}
Technicolor \citep{sabater2017dataset} provides 5 scenes of 50 frames at $2048{\times}1088$ from a $4{\times}4$ camera rig. Using the supplied undistorted images and per-camera intrinsics and extrinsics, we hold out camera 10 and average metrics across its 50 frames and the 5 scenes. \methodname{} and Uniform 4DSH train on the other 15 cameras with camera extent $2.5$, scaling the N3DV recipes of Appendix~\ref{app:impl} to each run length: densification and \methodname{}'s opacity decay run through the first half of training, final prunes occur at $0.6$, $0.7$, $0.8$, and $0.9$ of the schedule, and the position learning rate decays over the full run. \methodname{} trains for 20k iterations with a final-prune opacity threshold of $0.02$ instead of $0.1$, running 110 allocation events from iteration 570 to 9290 under the settings of Sec.~\ref{sec:impl} and Eq.~\eqref{eq:promotion}. Uniform 4DSH trains for 15k iterations and resets opacity at iterations 3000 and 6000; on ``Birthday'' and ``Train'', it reaches its 1.6M cap at iteration 4801 and suspends densification, pruning, and opacity resets until the first final prune. Table~\ref{tab:technicolor} reports these capped runs, whereas uncapped re-runs reach $27.64$ and $32.78$\,dB at $632$ and $510$\,MB.

\begin{table}[htbp]
\centering
\caption{\textbf{Quantitative results on Technicolor} \citep{sabater2017dataset}.
Sizes (MB) cover the 50-frame sequence, with STG's published per-frame size multiplied by 50 ($^{c}$: compressed).
$^{*}$Standardized evaluation: CEM-4DGS uses released checkpoints, baseline quality metrics come from each method's evaluation code (--: not computed), and ${\sim}$ marks estimated training times.
$^{1}$Training time on an RTX A6000. $^{2}$FPS and training time on ``Fabien''. $^{\dagger}$Visible neural Gaussians per frame.}
\label{tab:technicolor}
\footnotesize
\setlength{\tabcolsep}{2.1pt}
\renewcommand{\arraystretch}{1.08}
\begin{tabular*}{\linewidth}{@{\extracolsep{\fill}}lllllrrrrl@{}}
\toprule
& \multicolumn{4}{c}{Reconstruction quality}
& \multicolumn{4}{c}{Efficiency} & \\
\cmidrule(lr){2-5}\cmidrule(lr){6-9}
Method & PSNR$\uparrow$ & DSSIM$_1\downarrow$ & DSSIM$_2\downarrow$ &
LPIPS$\downarrow$ & FPS$\uparrow$ & Size & \#GS$\downarrow$ & Train$\downarrow$ & Hardware \\
\midrule
\multicolumn{10}{@{}l@{}}{\textit{Reported in the original papers}} \\
STG$^{1}$ & 33.56 & \rankcell{1}{0.040} & \rankcell{2}{0.019} & 0.084 & 87 & 55 & 0.37M & ${\sim}1$\,h & RTX 3090 \\
MEGA & 33.57 & 0.044 & \rankcell{3}{0.020} & 0.101 & 83 & $32^{c}$ & -- & -- & -- \\
Ex4DGS & 33.62 & \rankcell{3}{0.042} & \rankcell{2}{0.019} & 0.088 & -- & -- & -- & -- & -- \\
RD4DGS-L6 & 32.20 & 0.048 & -- & 0.100 & 113 & $20^{c}$ & -- & ${\sim}2$\,h & RTX 3090 \\
4D Scaffold-GS$^{2}$ & \rankcell{1}{34.11} & -- & -- & \rankcell{2}{0.072} & 111 & 278 & 1.27M & 2.5\,h & RTX A6000 \\
\midrule
\multicolumn{10}{@{}l@{}}{\textit{Standardized evaluation}} \\
STG$^{*}$ & 33.49 & \rankcell{2}{0.041} & -- & 0.085 & \rankcell{3}{203} & 59 & 0.39M & \rankcell{3}{${\sim}59$\,m} & RTX 4090 \\
CEM-4DGS$^{*}$ & \rankcell{3}{34.04} & \rankcell{1}{0.040} & \rankcell{1}{0.018} & \rankcell{3}{0.081} & 49 & 185 & 0.57M & ${\sim}3.8$\,h & RTX 4090 \\
RD4DGS-L6$^{*}$ & 32.10 & -- & -- & 0.101 & 153 & $20^{c}$ & 0.53M & ${\sim}3.0$\,h & RTX 4090 \\
Ex4DGS$^{*}$ & 33.58 & \rankcell{3}{0.042} & \rankcell{2}{0.019} & 0.085 & 124 & 165 & 0.45M & ${\sim}2.3$\,h & RTX 4090 \\
4D Scaffold-GS$^{*}$ & \rankcell{2}{34.05} & -- & -- & \rankcell{1}{0.069} & 40 & 385 & 1.15M$^{\dagger}$ & ${\sim}3.5$\,h & RTX 4090 \\
\midrule
Uniform 4DSH (15k) & 32.71 & 0.048 & 0.025 & 0.086 & \rankcell{2}{296} & 399 & 0.62M & \rankcell{2}{18.1\,m} & RTX 4090 \\
\textbf{\methodname{}} (20k) & 33.79 & \rankcell{1}{0.040} & \rankcell{2}{0.019} & \rankcell{2}{0.072} & \rankcell{1}{2034} & 211 & 0.93M & \rankcell{1}{7.6\,m} & RTX 4090 \\
\bottomrule
\end{tabular*}
\end{table}

\textbf{Standardized comparison.}
Published Technicolor studies predominantly report PSNR without standardized efficiency metrics. Table~\ref{tab:technicolor} pairs literature figures with standardized evaluations. Although 4D Scaffold-GS$^*$ \citep{cho2026scaffold} and CEM-4DGS$^*$ \citep{kang2025cem4dgs} reach higher PSNR than \methodname{} at $34.05$ and $34.04$ versus $33.79$\,dB, they train $27.8$--$30.3\times$ longer at $211$--$230$ versus $7.6$\,min and render at $40$--$49$\,FPS, compared with $2034$\,FPS for \methodname{}. Uniform 4DSH trains for $18.1$\,min and renders at $296$\,FPS. At $211$\,MB, our models are larger than those of STG$^*$, RD4DGS-L6$^*$, Ex4DGS$^*$, and CEM-4DGS$^*$ at $20$--$185$\,MB, while reducing storage by $47\%$ relative to Uniform 4DSH at $399$\,MB.

On the individual scenes ``Birthday'', ``Fabien'', ``Painter'', ``Theater'', and ``Train'', \methodname{} achieves $30.25$, $36.04$, $36.91$, $33.16$, and $32.57$\,dB, respectively, compared with $25.69$, $35.96$, $37.16$, $31.96$, and $32.77$\,dB for Uniform 4DSH, or $33.10$\,dB on average with the uncapped ``Birthday'' and ``Train'' runs. Mean DSSIM$_1$, DSSIM$_2$, and LPIPS are $0.040$, $0.019$, and $0.072$ for \methodname{} versus $0.048$, $0.025$, and $0.086$ for Uniform 4DSH, with $13.6$--$36.0\%$ of non-DC rows active ($24.2\%$ mean).

\textbf{Backbone transfer.}
To evaluate whether our appearance allocation strategy generalizes beyond our primary 4DGS backbone, we integrated it into the official Ex4DGS codebase \citep{lee2024ex4dgs} over the five Technicolor scenes (Table~\ref{tab:backbone-transfer}). The two backbones adopt fundamentally distinct motion representations: 4DGS relies on native 4D Gaussian primitives with a customized rasterizer, whereas Ex4DGS separates static and dynamic Gaussians, interpolating motion between keyframes with static spherical harmonics. Because \methodname{} updates appearance coefficients solely through rendering-loss gradients, porting it leaves the underlying motion models intact. As our 4DGS backbone natively employs 4DSH, Uniform 4DSH serves as its default reference.

\begin{table}[!ht]
\centering
\caption{\textbf{Backbone transfer on Technicolor.} 4DGS rows are from Table~\ref{tab:technicolor}; bold indicates the best within each backbone group.}
\label{tab:backbone-transfer}
\small
\setlength{\tabcolsep}{5pt}
\renewcommand{\arraystretch}{1.04}
\begin{tabular*}{\linewidth}{@{\extracolsep{\fill}}lcccc@{}}
\toprule
Variant & PSNR$\uparrow$ & FPS$\uparrow$ & Size (MB)$\downarrow$ & Train (min)$\downarrow$ \\
\midrule
\multicolumn{5}{@{}l@{}}{\textit{Ex4DGS backbone} \citep{lee2024ex4dgs}} \\
Ex4DGS (base, time-invariant SH) & 33.58 & 124 & 165 & \textbf{136} \\
\quad + Uniform 4DSH & 33.72 & 95 & 358 & 142 \\
\quad + \methodname{} & \textbf{33.75} & \textbf{168} & \textbf{152} & 138 \\
\midrule
\multicolumn{5}{@{}l@{}}{\textit{4DGS backbone} \citep{yang2024rt4dgs}} \\
Uniform 4DSH (15k) & 32.71 & 296 & 399 & 18 \\
\methodname{} (20k) & \textbf{33.79} & \textbf{2034} & \textbf{211} & \textbf{8} \\
\bottomrule
\end{tabular*}
\end{table}

On Ex4DGS, naively extending primitives with Uniform 4DSH inflates storage from $165$ to $358$\,MB and lowers frame rate from $124$ to $95$\,FPS for a $0.14$\,dB gain. In contrast, \methodname{} achieves $33.75$\,dB PSNR, matching Uniform 4DSH at $33.72$\,dB and gaining $+0.17$\,dB over base Ex4DGS, while cutting storage by $58\%$ from $358$ to $152$\,MB. It also raises rendering speed to $168$\,FPS, which is $1.77\times$ Uniform 4DSH and $1.35\times$ base Ex4DGS, at comparable training time of $138$ versus $136$\,min. On 4DGS, \methodname{} at 20k iterations exceeds Uniform 4DSH at 15k by $1.08$\,dB, or $0.69$\,dB against Uniform 4DSH without its 1.6M-Gaussian cap, while using $47\%$ less storage at $211$ versus $399$\,MB, rendering at $2034$ versus $296$\,FPS, and training in $7.6$ versus $18.1$\,min. Although reconstruction gains over Uniform 4DSH reflect each backbone's representation, at $+0.03$\,dB on Ex4DGS versus $+1.08$\,dB on 4DGS, \methodname{} consistently reduces storage by $47$--$58\%$ and accelerates rendering by $1.77\times$ on Ex4DGS and $6.87\times$ on 4DGS.

\FloatBarrier

\Needspace{8\baselineskip}
\subsection{VRU Basketball Benchmark}
\label{app:vru}

\textbf{Setup and training recipe.}
VRU Basketball, evaluated in Swift4D \citep{wu2025swift4d}, contains two 250-frame basketball game sequences, ``GZ'' and ``DG'', recorded at $1920{\times}1080$ and 25\,FPS by 34 cameras along an arc. Matching Swift4D's segment length for dynamic baselines, we use the first 20 frames, undistort all views to a common pinhole model via first-frame COLMAP calibrations as on MeetRoom, hold out cameras 0, 10, 20, and 30, and average metrics over their 80 frames and the 2 scenes (Table~\ref{tab:vru}). \methodname{} and Uniform 4DSH train on the other 30 cameras with camera extent $2.5$, scaling the N3DV recipes of Appendix~\ref{app:impl} to each run length as in Appendix~\ref{app:technicolor}. \methodname{} trains for 7k iterations, runs 34 allocation events from iteration 570 to 3210 under the settings of Sec.~\ref{sec:impl}, and accepts proposals by Eq.~\eqref{eq:promotion}. It uses a FastGS tile multiplier of $1$ rather than $0.5$, retained from earlier VRU runs after $0.5$ produced 16-pixel tile seams on test renders. Uniform 4DSH keeps FastGS's $0.5$ multiplier as on the other datasets and exhibits these tile edges: luminance steps across tile boundaries are $1.11\times$ those elsewhere, compared with $1.01\times$ in ground truth and $1.00\times$ for \methodname{}. It trains for 10k iterations and resets opacity once at iteration 3000 without reaching its 1.6M cap.

\begin{table}[!ht]
\centering
\caption{\textbf{Quantitative results on VRU Basketball.}
Sizes (MB) and training times cover the 20-frame sequence. FastGS tile multiplier: $1$ for \methodname{}, $0.5$ for Uniform 4DSH.}
\label{tab:vru}
\footnotesize
\setlength{\tabcolsep}{2.1pt}
\renewcommand{\arraystretch}{1.08}
\begin{tabular*}{\linewidth}{@{\extracolsep{\fill}}lllllrrrr@{}}
\toprule
& \multicolumn{4}{c}{Reconstruction quality}
& \multicolumn{4}{c}{Efficiency} \\
\cmidrule(lr){2-5}\cmidrule(l){6-9}
Method & PSNR$\uparrow$ & DSSIM$_1\downarrow$ & DSSIM$_2\downarrow$ &
LPIPS$\downarrow$ & FPS$\uparrow$ & Size & \#GS$\downarrow$ & Train$\downarrow$ \\
\midrule
Uniform 4DSH (10k) & 28.96 & 0.040 & 0.021 & 0.062 & 186 & 552 & 0.86M & 11.8\,m \\
\textbf{\methodname{}} (7k) & 29.18 & 0.043 & 0.023 & 0.080 & 2205 & 88 & 0.71M & 2.0\,m \\
\bottomrule
\end{tabular*}
\end{table}

On ``GZ'' and ``DG'', \methodname{} achieves $30.14$ and $28.21$\,dB, respectively, compared with $30.21$ and $27.71$\,dB for Uniform 4DSH. Active non-DC-row shares are $7.5$--$7.7\%$ (mean $7.6\%$).
\par
\FloatBarrier

\Needspace{6\baselineskip}
\section{Detailed Results}
\label{app:detailed}

\textbf{4DGS reproduction.}
We trained 4DGS using the authors' released code because no reusable N3DV
checkpoints were available to us. The original paper reports
$32.01$\,dB mean PSNR (Table~1 of \citealp{yang2024rt4dgs}), whereas our
reproduction, marked 4DGS$^{*}$ in Table~\ref{tab:perscene}, reaches
$30.15$\,dB, a gap of $1.86$\,dB.
The discrepancy is concentrated in ``flame steak'' and ``sear steak'':
we obtain $28.34$ and $28.84$\,dB, compared with $34.03$ and $33.51$\,dB
in the original paper's Table~4. These deficits of $5.69$ and $4.67$\,dB
account for approximately $93\%$ of the mean gap; the other four scenes
differ from the original results by at most $0.45$\,dB, and the other methods
in Table~\ref{tab:perscene} reach $29.99$--$34.17$\,dB on the two steak scenes.
We report this as an unresolved reproduction gap rather than an intrinsic
limit of 4DGS, as the scores alone do not establish whether training diverged.
Even across the 4 scenes other than ``flame steak'' and ``sear steak'',
Table~\ref{tab:perscene} shows a mean PSNR of $31.44$\,dB for \methodname{} (7k)
versus $30.93$\,dB for 4DGS$^{*}$, a gain of $0.51$\,dB with per-scene gains of
$0.21$--$0.76$\,dB, confirming that our advantage is not confined to the two
scenes affected by the reproduction gap.

\textbf{Sources of the N3DV baseline rows.}
In Table~\ref{tab:n3dv}, 4DGaussians$^{*}$ and 4DGS$^{*}$ were retrained with the
official code, and every value in their rows is measured by us.
Swift4D$^{*}$ quality, FPS, size and Gaussian count come from the released
checkpoints; its training time comes from our retraining with the official code.
E-D3DGS$^{*}$ FPS is measured by us; its quality, size, and
training time are quoted from the original paper, as marked in the table.
We time \methodname{} and Uniform 4DSH over 4 passes of the 300 test frames,
dropping the first 11 frames of each pass.
The STG, RD4DGS-L6, and MEGA rows quote the original papers;
their FPS and training times were measured on the authors' hardware.
STG reports $40$--$60$\,min per 50-frame
model, so its entry counts six such models.

\textbf{Ex4DGS and Mango-GS.}
Ex4DGS$^{*}$ and Mango-GS$^{*}$ are rendered from the authors' released checkpoints, so we do not measure their training times; Table~\ref{tab:n3dv} quotes the training time reported for Ex4DGS. The released Mango-GS models are trained and evaluated at $676\times507$, and the $31.89$\,dB reported in the original paper is computed at this resolution; rendering the released weights at $676\times507$ gives $31.74$\,dB. Tables~\ref{tab:n3dv} and~\ref{tab:perscene} evaluate them at $1352\times1014$ like every other method, where they reach $28.55$\,dB, and time Mango-GS per frame, with one deformation step and one rasterization for each rendered frame ($79$\,FPS). With the timing of the original paper, which runs one deformation step per four-frame window and divides its cost among the four frames, the same models reach $184$\,FPS at $1352\times1014$.

\begin{figure}[!htbp]
\centering
\includegraphics[width=\linewidth]{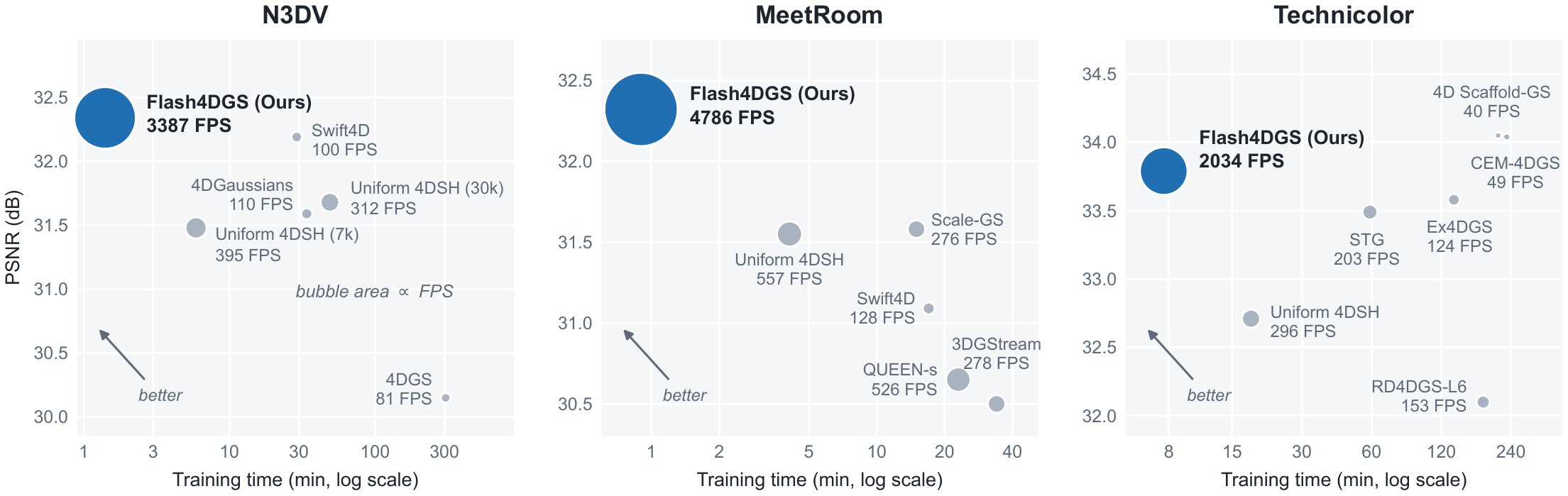}
\caption{\textbf{Quality--efficiency trade-off on N3DV (Table~\ref{tab:n3dv}), MeetRoom (Table~\ref{tab:meetroom}), and Technicolor (Table~\ref{tab:technicolor}).} Each panel plots the standardized rows with measured training times.}
\label{fig:table1_radar}
\end{figure}

\textbf{Quality--efficiency trade-off across benchmarks.}
Fig.~\ref{fig:table1_radar} summarizes the trade-offs from Tables~\ref{tab:n3dv}, \ref{tab:meetroom}, and~\ref{tab:technicolor}.
Among all standardized methods evaluated on our hardware, \methodname{} attains the highest PSNR on both N3DV and MeetRoom: every smaller model on N3DV achieves lower PSNR, and on MeetRoom ours is also the smallest model overall. On Technicolor, the only two standardized methods with higher PSNR, 4D Scaffold-GS$^*$ and CEM-4DGS$^*$, train $27.8$--$30.3\times$ longer and render at $40$--$49$ FPS; apart from CEM-4DGS$^*$ at $185$ versus $211$\,MB, every smaller model achieves lower PSNR. Across all three benchmarks, \methodname{} pairs high reconstruction quality with short training, real-time rendering, and moderate storage.

\begin{table}[htbp]
\centering
\caption{\textbf{Per-scene Neural 3D Video results} under the protocol of Table~\ref{tab:n3dv} and Appendix~\ref{app:impl}.
$^{*}$Official code or released checkpoints (Ex4DGS and Mango-GS use released checkpoints without measured training times).
Bold marks the best value per metric and scene.}
\label{tab:perscene}
\small
\setlength{\tabcolsep}{3.2pt}
\renewcommand{\arraystretch}{0.84}
\setlength{\aboverulesep}{0.2ex}\setlength{\belowrulesep}{0.3ex}
\begin{tabular*}{\linewidth}{@{\extracolsep{\fill}}lrrrrrrr@{}}
\toprule
Method / metric & ``coffee'' & ``spinach'' & ``beef'' &
``salmon'' & ``flame'' & ``sear'' & Mean \\
\midrule
\multicolumn{8}{@{}l@{}}{4DGaussians$^{*}$ \citep{wu2024fourdgaussians}} \\
\quad PSNR & {\textbf{29.23}} & {33.01} & {31.64} & {29.18} & {33.70} & {32.77} & {31.59} \\
\quad DSSIM$_1$ & {0.048} & {0.029} & {0.030} & {0.047} & {0.024} & {0.024} & {0.033} \\
\quad DSSIM$_2$ & {0.026} & {0.014} & {0.015} & {0.025} & {0.011} & {0.011} & {0.017} \\
\quad LPIPS & {0.081} & {0.048} & {0.051} & {0.079} & {0.039} & {0.040} & {0.056} \\
\quad FPS & {98} & {113} & {121} & {97} & {119} & {115} & {110} \\
\quad Size (MB) & {\textbf{41}} & {\textbf{41}} & {\textbf{41}} & {\textbf{42}} & {\textbf{39}} & {\textbf{40}} & {\textbf{41}} \\
\quad Train (min) & {52} & {24} & {25} & {52} & {25} & {24} & {34} \\
\midrule
\multicolumn{8}{@{}l@{}}{Swift4D$^{*}$ \citep{wu2025swift4d}} \\
\quad PSNR & {29.12} & {33.02} & {33.72} & {\textbf{29.68}} & {33.63} & {33.94} & {32.19} \\
\quad DSSIM$_1$ & {\textbf{0.043}} & {0.026} & {0.024} & {0.041} & {0.022} & {0.021} & {0.030} \\
\quad DSSIM$_2$ & {\textbf{0.024}} & {0.013} & {0.012} & {\textbf{0.022}} & {0.010} & {0.010} & {\textbf{0.015}} \\
\quad LPIPS & {\textbf{0.059}} & {0.042} & {0.039} & {\textbf{0.055}} & {0.032} & {0.031} & {\textbf{0.043}} \\
\quad FPS & {88} & {104} & {100} & {87} & {105} & {114} & {100} \\
\quad Size (MB) & {117} & {75} & {193} & {117} & {187} & {185} & {146} \\
\quad Train (min) & {30} & {27} & {28} & {30} & {29} & {29} & {29} \\
\midrule
\multicolumn{8}{@{}l@{}}{4DGS$^{*}$ \citep{yang2024rt4dgs}} \\
\quad PSNR & {28.39} & {32.84} & {33.56} & {28.93} & {28.34} & {28.84} & {30.15} \\
\quad DSSIM$_1$ & {0.045} & {0.025} & {0.024} & {0.043} & {0.026} & {0.025} & {0.031} \\
\quad DSSIM$_2$ & {0.025} & {0.012} & {0.012} & {0.024} & {0.014} & {0.013} & {0.017} \\
\quad LPIPS & {0.071} & {0.039} & {\textbf{0.036}} & {0.066} & {0.041} & {0.040} & {0.049} \\
\quad FPS & {48} & {92} & {102} & {49} & {87} & {107} & {81} \\
\quad Size (MB) & {2833} & {2328} & {2021} & {2351} & {2557} & {1803} & {2315} \\
\quad Train (min) & {378} & {285} & {294} & {341} & {306} & {243} & {308} \\
\midrule
\multicolumn{8}{@{}l@{}}{Ex4DGS$^{*}$ \citep{lee2024ex4dgs}} \\
\quad PSNR & {28.38} & {32.69} & {33.16} & {28.39} & {33.39} & {33.19} & {31.53} \\
\quad DSSIM$_1$ & {0.050} & {0.029} & {0.028} & {0.047} & {0.025} & {0.026} & {0.034} \\
\quad DSSIM$_2$ & {0.028} & {0.014} & {0.014} & {0.026} & {0.012} & {0.013} & {0.018} \\
\quad LPIPS & {0.085} & {0.053} & {0.052} & {0.081} & {0.044} & {0.045} & {0.060} \\
\quad FPS & {61} & {96} & {93} & {62} & {94} & {83} & {82} \\
\quad Size (MB) & {136} & {124} & {129} & {134} & {106} & {98} & {121} \\
\midrule
\multicolumn{8}{@{}l@{}}{Mango-GS$^{*}$ \citep{huang2026mangogs}} \\
\quad PSNR & {26.28} & {29.33} & {29.48} & {26.08} & {29.99} & {30.14} & {28.55} \\
\quad DSSIM$_1$ & {0.065} & {0.048} & {0.048} & {0.065} & {0.042} & {0.041} & {0.051} \\
\quad DSSIM$_2$ & {0.039} & {0.027} & {0.027} & {0.039} & {0.023} & {0.022} & {0.030} \\
\quad LPIPS & {0.092} & {0.075} & {0.075} & {0.093} & {0.064} & {0.062} & {0.077} \\
\quad FPS & {136} & {53} & {54} & {126} & {52} & {54} & {79} \\
\quad Size (MB) & {55} & {144} & {149} & {54} & {139} & {137} & {113} \\
\midrule
\multicolumn{8}{@{}l@{}}{Uniform 4DSH (30k)} \\
\quad PSNR & {28.37} & {33.47} & {32.93} & {28.72} & {33.13} & {33.48} & {31.68} \\
\quad DSSIM$_1$ & {0.046} & {0.026} & {0.032} & {0.043} & {0.023} & {0.027} & {0.033} \\
\quad DSSIM$_2$ & {0.026} & {0.013} & {0.018} & {0.024} & {0.012} & {0.015} & {0.018} \\
\quad LPIPS & {0.062} & {\textbf{0.038}} & {0.047} & {0.059} & {0.032} & {0.044} & {0.047} \\
\quad FPS & {256} & {353} & {333} & {284} & {317} & {329} & {312} \\
\quad Size (MB) & {739} & {702} & {719} & {743} & {686} & {697} & {714} \\
\quad Train (min) & {48} & {49} & {49} & {49} & {49} & {48} & {49} \\
\midrule
\multicolumn{8}{@{}l@{}}{Uniform 4DSH (7k)} \\
\quad PSNR & {27.72} & {32.96} & {33.25} & {27.78} & {33.44} & {33.76} & {31.48} \\
\quad DSSIM$_1$ & {0.048} & {0.025} & {0.024} & {0.046} & {0.021} & {\textbf{0.020}} & {0.031} \\
\quad DSSIM$_2$ & {0.027} & {0.012} & {0.011} & {0.026} & {0.010} & {\textbf{0.009}} & {0.016} \\
\quad LPIPS & {0.075} & {0.042} & {0.041} & {0.073} & {0.033} & {0.031} & {0.049} \\
\quad FPS & {369} & {385} & {421} & {367} & {422} & {407} & {395} \\
\quad Size (MB) & {370} & {341} & {347} & {381} & {316} & {294} & {342} \\
\quad Train (min) & {6.2} & {5.7} & {5.7} & {6.3} & {5.9} & {5.6} & {5.9} \\
\midrule
\multicolumn{8}{@{}l@{}}{\textbf{\methodname{}} (7k)} \\
\quad PSNR & {28.84} & {\textbf{33.60}} & {\textbf{34.18}} & {29.14} & {\textbf{34.12}} & {\textbf{34.17}} & {\textbf{32.34}} \\
\quad DSSIM$_1$ & {\textbf{0.043}} & {\textbf{0.024}} & {\textbf{0.022}} & {\textbf{0.040}} & {\textbf{0.020}} & {\textbf{0.020}} & {\textbf{0.028}} \\
\quad DSSIM$_2$ & {\textbf{0.024}} & {\textbf{0.011}} & {\textbf{0.010}} & {\textbf{0.022}} & {\textbf{0.009}} & {\textbf{0.009}} & {\textbf{0.015}} \\
\quad LPIPS & {0.072} & {0.039} & {0.038} & {0.067} & {\textbf{0.031}} & {\textbf{0.030}} & {0.046} \\
\quad FPS & {\textbf{3022}} & {\textbf{3397}} & {\textbf{3498}} & {\textbf{2980}} & {\textbf{3718}} & {\textbf{3704}} & {\textbf{3387}} \\
\quad Size (MB) & {81} & {69} & {70} & {90} & {62} & {52} & {71} \\
\quad Train (min) & {\textbf{1.5}} & {\textbf{1.3}} & {\textbf{1.3}} & {\textbf{1.5}} & {\textbf{1.3}} & {\textbf{1.3}} & {\textbf{1.4}} \\
\quad Appearance capacity & {7.0\%} & {5.7\%} & {6.4\%} & {7.3\%} & {5.8\%} & {6.1\%} & {6.4\%} \\
\bottomrule
\end{tabular*}
\end{table}
\FloatBarrier

\Needspace{5\baselineskip}
\subsection{Qualitative Results on Every Scene}
\label{app:qualitative-all}
\begin{figure}[!ht]
\centering
\includegraphics[width=\linewidth]{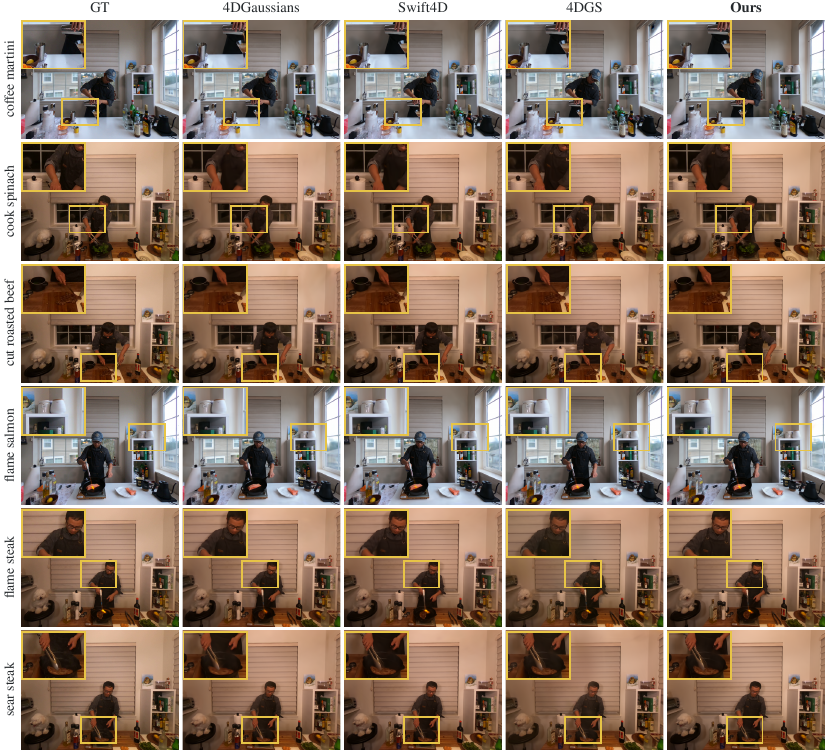}
\caption{\textbf{Neural 3D Video, every scene.}  Held-out camera, against
4DGaussians, Swift4D, and 4DGS.
{Our method leads in five of the six windows, by $0.2$--$1.5$\,dB over the
strongest baseline; the gap is largest on the face in ``flame steak'',
which 4DGS blurs and darkens.}}
\label{fig:qual-n3dv-all}
\end{figure}

\begin{figure}[htbp]
\centering
\includegraphics[width=\linewidth]{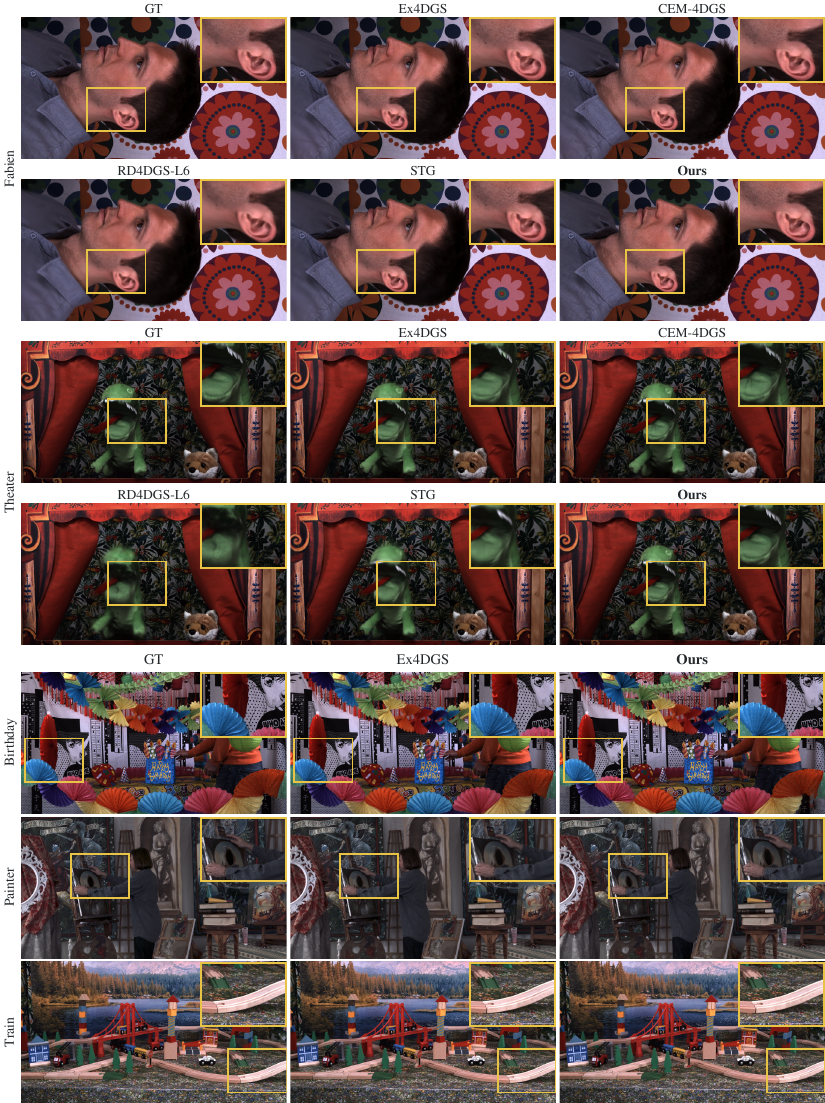}
\caption{\textbf{Technicolor, every scene.}  Held-out camera 10; \methodname{}: the 20k runs of Table~\ref{tab:technicolor}.  Top:
``Fabien'' and ``Theater'', each in two rows of three cells (the ground
truth, our reproduction of Ex4DGS, and the released CEM-4DGS model; then our reproductions of
RD4DGS-L6 and STG, and \methodname{}).  Bottom: the other three scenes
against our reproduction of Ex4DGS.
For ``Fabien'' and ``Theater'' we trained STG and RD4DGS-L6 with the official code and rendered the released CEM-4DGS checkpoints;
their held-out PSNRs (STG $35.68$/$31.10$, RD4DGS-L6 $32.69$/$30.08$, CEM-4DGS $35.67$/$32.28$\,dB) lie within $0.21$\,dB of the
per-scene values published by their authors.
{Per-window gains over the strongest baseline are $1.0$--$4.1$\,dB; on
``Theater'' every baseline smears the moving puppet,
and on ``Birthday'' Ex4DGS blurs the paper fans and the printed dots.}}
\label{fig:qual-technicolor-all}
\end{figure}

\begin{figure}[!ht]
\centering
\includegraphics[width=\linewidth]{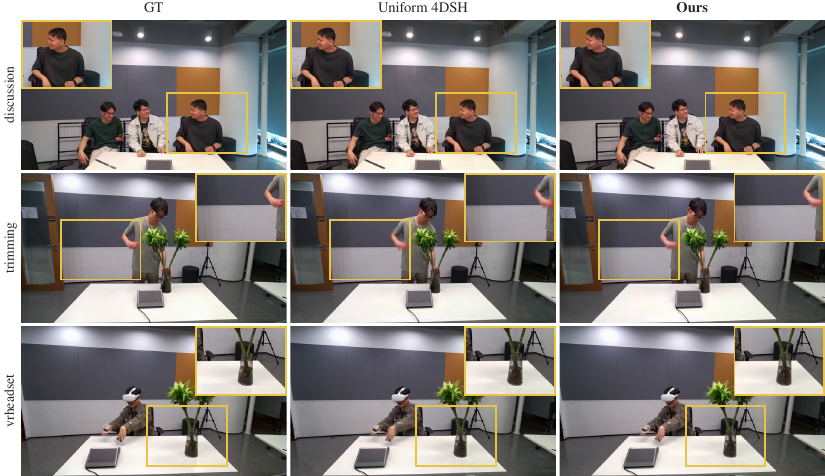}
\caption{\textbf{MeetRoom, every scene.}  Held-out camera; Uniform 4DSH is
the unchanged baseline of Sec.~\ref{sec:impl}.
{Per-window gains are $0.4$--$4.0$\,dB, largest in ``discussion'', where
Uniform 4DSH smears the white sleeve of the middle person across the wall.}}
\label{fig:qual-meetroom-all}
\end{figure}

\begin{figure}[!ht]
\centering
\includegraphics[width=\linewidth]{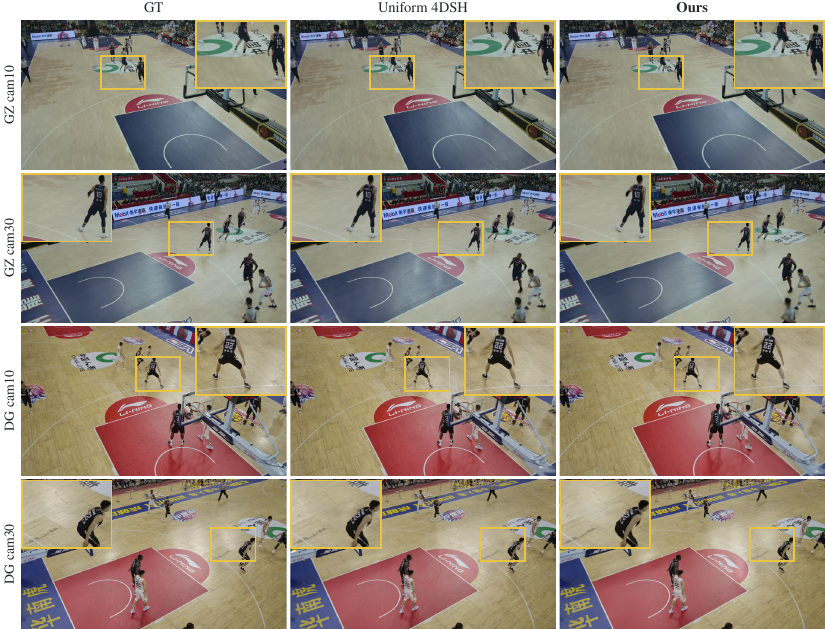}
\caption{\textbf{VRU Basketball, every scene.}  Two held-out views per scene,
rendered by the runs of Table~\ref{tab:vru}.
{Per-window gains are $2.3$--$5.4$\,dB; in ``GZ cam30'' and ``DG cam10''
Uniform 4DSH blurs the moving arm and hand.}}
\label{fig:qual-vru-all}
\end{figure}

Figures~\ref{fig:qual-n3dv-all}, \ref{fig:qual-technicolor-all},
\ref{fig:qual-meetroom-all}, and~\ref{fig:qual-vru-all} show held-out frames of
every scene on N3DV, Technicolor, MeetRoom, and VRU Basketball in the layout of
Fig.~\ref{fig:qualitative}.
Zoomed windows highlight moving regions where baselines degrade.

\FloatBarrier

\FloatBarrier

\Needspace{10\baselineskip}
\subsection{Temporal Consistency}
\label{app:temporal}
\begin{figure}[!ht]
\centering
\includegraphics[width=\linewidth]{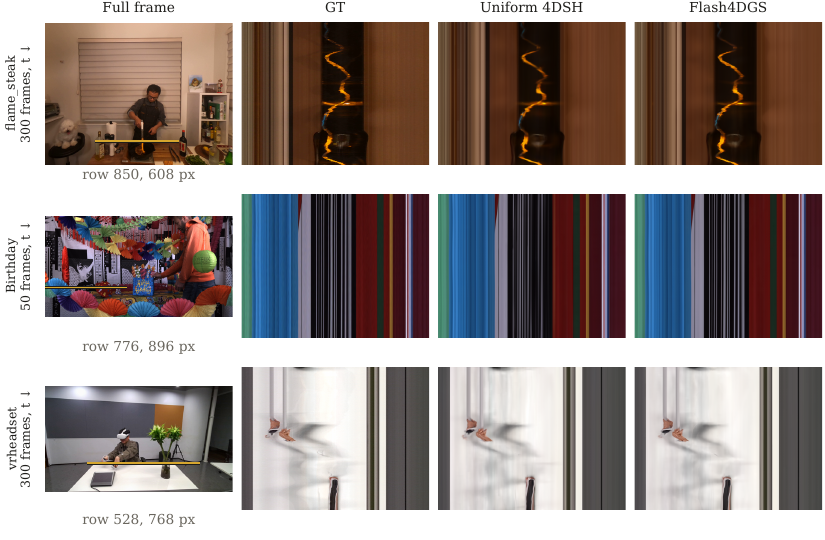}
\caption{\textbf{Temporal coherence under selective appearance allocation.}
The marked image row is stacked over test frames, with time increasing
downward. Our renderings follow the ground-truth temporal structure and are
about as coherent as Uniform 4DSH.}
\label{fig:temporal-profiles}
\end{figure}

We evaluate temporal consistency using the models of
Appendix~\ref{app:qualitative-all} and, on Technicolor, the Uniform 4DSH runs of
Table~\ref{tab:technicolor}. On each static held-out camera, we measure
frame-to-frame change by the channel-averaged pixel difference magnitude in both
the rendered and ground-truth videos, and define temporal error as the absolute
difference between these two magnitudes averaged over pixels and time. Across
the evaluated diagnostic sequences, selective appearance allocation matches or
slightly improves upon Uniform 4DSH: on an 8-bit scale, errors differ by less
than $0.03$ levels on N3DV, while \methodname{} achieves lower error on all five
Technicolor scenes by up to $0.031$ levels and on all three MeetRoom scenes by
$0.026$--$0.061$ levels. Consistent with these measurements, the space--time
slices in Fig.~\ref{fig:temporal-profiles} trace coherent trajectories that
follow the ground-truth motion.

\FloatBarrier

\Needspace{7\baselineskip}
\subsection{Capacity and Image Contribution}
\label{app:level-separation}
\begin{figure}[!ht]
\centering
\includegraphics[width=\linewidth]{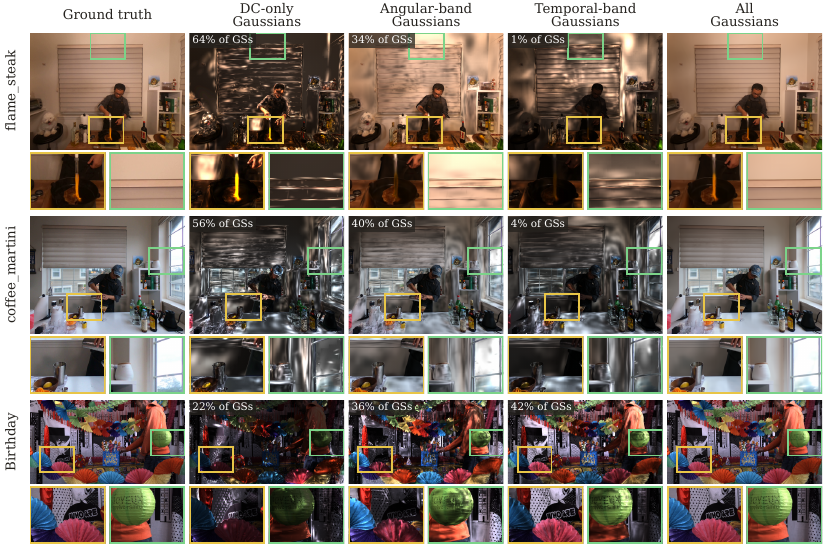}
\caption{\textbf{Gaussians with higher capacity carry most visible
content.} Panels group Gaussians by their highest active band and show
the full render weighted by each group's per-pixel compositing share.
Contrast is enhanced per panel for legibility; labels give the fraction of
all Gaussians in each group.}
\label{fig:level-separation}
\end{figure}

The learned allocation concentrates appearance capacity on Gaussians that
contribute more to the image (Fig.~\ref{fig:level-separation}). In the displayed
examples, DC-only Gaussians make up much of the model but carry little
compositing weight, while Gaussians with angular or temporal bands
account for most of the visible content.  Together with the visibility trend in
Fig.~\ref{fig:occlusion}, this pattern shows why primitive counts alone are
an incomplete measure of appearance allocation.

\FloatBarrier

\Needspace{18\baselineskip}
\section{Failure Cases and Limitations}
\label{sec:limitations}

\begingroup
\emergencystretch=2.5em
\setlength{\intextsep}{2pt}
\setlength{\columnsep}{8pt}
\begin{wrapfigure}[16]{r}{0.50\textwidth}
\centering
\includegraphics[width=\linewidth]{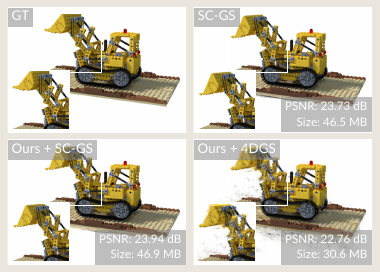}
\caption{\textbf{Failure on D-NeRF ``lego''.}
Floating artifacts in our 4DGS variant.}
\label{fig:failcases}
\end{wrapfigure}

In D-NeRF ``lego''~\citep{pumarola2021dnerf}, our 4DGS variant produces
floating artifacts around moving regions (Fig.~\ref{fig:failcases}).
A monocular sequence observes each instant from only one viewpoint,
leaving depth and motion weakly constrained~\citep{liang2025monocular}.
Our allocator forms and verifies appearance proposals with geometry and
motion fixed, so both stages depend on the current spatial estimates.
An appearance update can therefore compensate for errors in these
estimates and reduce rendering loss on both verification sets while
leaving misplaced Gaussians uncorrected. Our formulation adds no explicit
geometric or motion-consistency constraints to resolve this ambiguity.
Pairing our allocator with SC-GS~\citep{huang2024scgs}, whose sparse control points regularize monocular motion, removes these floaters (Fig.~\ref{fig:failcases}, bottom left), though SC-GS's per-frame deformation then bounds overall rendering speed.
\par
\ifnum\value{WF@wrappedlines}>1
  \vspace{\the\numexpr\value{WF@wrappedlines}-1\relax\baselineskip}
\fi
\WFclear
\endgroup
\FloatBarrier

\end{document}